\documentclass[letterpaper]{article} % DO NOT CHANGE THIS
\usepackage{aaai2027}  % DO NOT CHANGE THIS
\usepackage{amsmath} 
\usepackage[hyphens]{url}  % DO NOT CHANGE THIS
\usepackage{graphicx} % DO NOT CHANGE THIS
\usepackage{natbib}  % DO NOT CHANGE THIS AND DO NOT ADD ANY OPTIONS TO IT
\usepackage{caption} % DO NOT CHANGE THIS AND DO NOT ADD ANY OPTIONS TO IT
\usepackage{algorithm}
\usepackage{algorithmic}

\usepackage{newfloat}
\usepackage{listings}
\DeclareCaptionStyle{ruled}{labelfont=normalfont,labelsep=colon,strut=off} % DO NOT CHANGE THIS
\floatstyle{ruled}
\newfloat{listing}{tb}{lst}{}
\floatname{listing}{Listing}

\usepackage{booktabs}
\usepackage{makecell}
\usepackage{amssymb}
\usepackage[table]{xcolor}
\usepackage{multirow}
\newif\ifshowchanges
\showchangesfalse
\newcommand{\rev}[1]{\ifshowchanges{\color{red}#1}\else#1\fi}

\newcommand{\se}[1]{\rev{{\scriptsize$\pm$#1}}}

\title{VM-VLA: Viewpoint-Robust Monocular Vision-Language-Action Model via \\ Multi-View Representation Learning}
\author{
    Hoonhee Cho\textsuperscript{\rm 1}\equalcontrib\thanks{Now at Artificial Intelligence Graduate School, Gwangju Institute of Science and Technology (GIST).},
    Jae-Young Kang\textsuperscript{\rm 1}\equalcontrib,
    Youngho Kim\textsuperscript{\rm 1}\equalcontrib,
    Taeyeop Lee\textsuperscript{\rm 2},
    Minjun Kang\textsuperscript{\rm 1},
    Kuk-Jin~Yoon\textsuperscript{\rm 1}\corresponding
}
\affiliations{
    \textsuperscript{\rm 1}Korea Advanced Institute of Science and Technology (KAIST)\\
    \textsuperscript{\rm 2}Korea Institute of Science and Technology (KIST)\\
    \{gnsgnsgml, mickeykang, kmax2001\}@kaist.ac.kr, taeyeop.trevor@gmail.com, \{kmmj2005, kjyoon\}@kaist.ac.kr
}

\nocopyright % arXiv extended version
\begin{document}

\maketitle

\begin{figure*}[t!]
\begin{center}
\includegraphics[width=.90\linewidth]{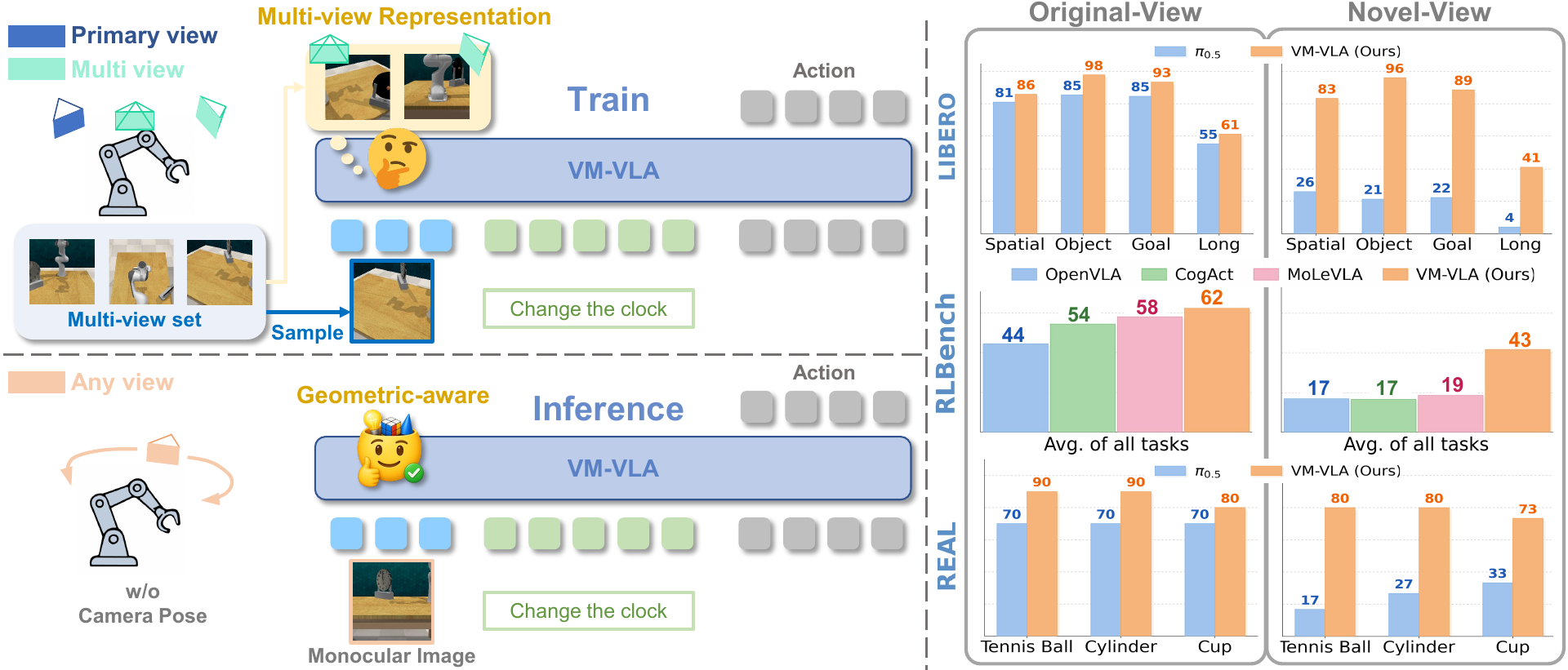}
\caption{\textbf{VM-VLA: Viewpoint-Robust Monocular Vision-Language-Action Model via Multi-View Representation Learning.}
VM-VLA uses only a single RGB image at inference time, while learning to distill geometric knowledge from posed multi-view observations into a monocular policy during training. This enables substantially improved robustness to novel camera viewpoints, as validated on two simulation benchmarks and real-world robot experiments.}
\label{fig:teaser}
\end{center}
\end{figure*}

\begin{abstract}
Monocular Vision-Language-Action (VLA) policies offer a simple and deployable interface for robot manipulation, requiring only a single RGB image at inference time. However, they remain highly sensitive to camera viewpoint changes. Even when the scene and language instruction remain unchanged, shifts in camera pose can substantially degrade task performance. This sensitivity arises because fixed-view demonstrations can encourage policies to rely on view-specific appearance cues. We propose VM-VLA, a viewpoint-robust monocular VLA framework that leverages multi-view information during training while preserving the standard single-image inference interface. VM-VLA increases viewpoint diversity through novel-view observations generated by a pretrained 3D foundation model, encourages geometry-aware representations with cross-view reconstruction, and conditions action prediction on coarse relative viewpoint changes. Together, these training signals enable a monocular policy to benefit from multi-view geometric cues without requiring additional cameras at test time. Across two simulation benchmarks and real-world robot experiments, VM-VLA consistently improves performance under the original camera viewpoint, as well as robustness to unseen viewpoints, outperforming existing VLA baselines while retaining the simplicity of standard monocular VLA inference.
\end{abstract}

\begin{links}
    \link{Project Page}{https://vmvla.github.io}
\end{links}

\section{Introduction}
 Vision-Language-Action (VLA) models~\cite{bjorck2025gr00t, black2024pi_0, intelligence2025pi05, kim2024openvla} have recently emerged as a promising paradigm for robot manipulation, mapping visual observations and natural-language instructions to low-level actions. Trained on large-scale demonstration data, VLAs have shown progress across tasks, objects, and environments, and are studied as a scalable path toward general-purpose embodied policies~\cite{brohan2022rt, o2024open, team2024octo}.

Within this broader direction, monocular VLA offers a practical visual interface in which a policy predicts actions from a single RGB observation~\cite{kim2024openvla,qu2025spatialvla,tian2024view}. This setting is widely used in robot-learning benchmarks~\cite{james2020rlbench,liu2023libero} and is relevant to real-world deployment, where additional cameras may be limited by hardware constraints, workspace layout, and calibration overhead. Monocular VLA therefore provides a meaningful setting for studying language-conditioned manipulation under limited visual sensing.

However, current monocular VLA policies remain sensitive to camera viewpoint changes. Even modest shifts in camera position or orientation can degrade task success rates, despite the underlying scene, object arrangement, and language instruction remaining unchanged. This sensitivity largely stems from the training distribution: many robot demonstration datasets are collected from a narrow set of fixed viewpoints, encouraging policies to rely on view-specific appearance cues rather than viewpoint-robust scene representations. This becomes problematic in deployment, where cameras may be remounted, replaced, or moved across workspaces.
One might naively expose the policy to a broader range of camera viewpoints during training. 
\rev{However, these views sparsely cover the continuous viewpoint space, making generalization to unseen camera configurations difficult.}

To address this, we propose VM-VLA, a viewpoint-robust monocular VLA framework that generalizes to viewpoints well beyond those observed during training, while preserving the standard single-camera interface at test time.
Our key insight is that, although test-time deployment is constrained to a single view, training need not be. Additional camera views collected under controlled data-collection conditions provide geometric and appearance cues that monocular demonstrations alone cannot capture. Therefore, VM-VLA uses these cues as training supervision to learn representations that generalize beyond the observed camera configurations.

Concretely, VM-VLA augments training data with novel-view observations generated by a pretrained 3D foundation model, exposing the policy to diverse viewpoints. It also introduces a cross-view reconstruction objective that encourages scene-geometry encoding by predicting alternative views at the same timestep. Finally, VM-VLA conditions the action policy on a coarse estimate of the relative change in viewpoint, allowing the policy to account for viewpoint-dependent variations.

As shown in Fig.~\ref{fig:teaser}, VM-VLA retains the simplicity and low deployment cost of monocular VLA while improving generalization to unseen viewpoints. We validate this on LIBERO~\cite{liu2023libero}, RLBench~\cite{james2020rlbench}, and real-world manipulation tasks, where strong monocular VLA baselines substantially degrade under viewpoint shifts.
Our contributions are summarized as follows:
\begin{itemize}
    \item We identify camera viewpoint sensitivity as a key limitation of monocular VLA policies, where even small camera pose changes can degrade performance.
    \item We propose VM-VLA, which enriches monocular VLA training with multi-view knowledge through novel-view augmentation, a cross-view reconstruction objective for geometry-aware representations, and pose-aware action conditioning for viewpoint-aware action prediction.
    
    \item Extensive experiments on LIBERO, RLBench, and real-world robot manipulation settings show that VM-VLA substantially improves robustness to viewpoint shifts while preserving the simplicity and deployment cost of standard monocular VLA inference.
\end{itemize}
\section{Related Work}
\subsection{Monocular Vision-Language-Action}

Recent Vision-Language-Action (VLA) models have made strong progress in end-to-end robotic control from visual observations and language instructions~\cite{lin2025echovla, lin2025evo, liu2026activevla}. Many recent works consider the monocular VLA setting, where the policy operates from a single RGB observation and a task instruction~\cite{kim2024openvla, qu2025spatialvla, zhang2026mole}, offering a simple and scalable interface for manipulation. However, most monocular VLA methods are developed and evaluated under fixed camera configurations, leaving deployment-time robustness to viewpoint changes largely unaddressed. Our work adopts the same monocular inference interface, but focuses on improving viewpoint generalization without altering the standard single-camera test-time setting.

\begin{figure*}[t!]
\centering
\includegraphics[width=0.95\linewidth]{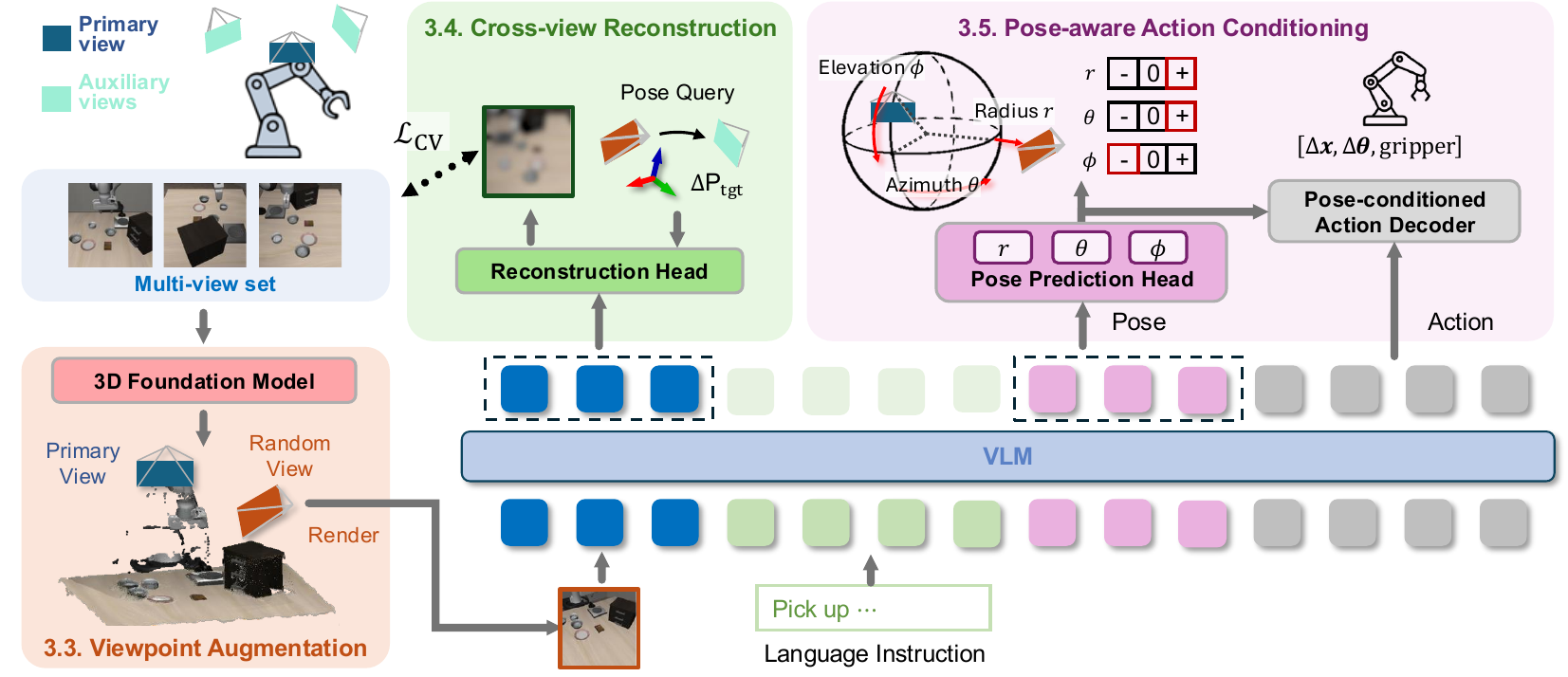}
\caption{\textbf{Overall framework.}
VM-VLA aims to improve viewpoint robustness in monocular VLA by using multi-view information only during training while maintaining a single-image inference interface.
It augments demonstrations with novel-view observations generated by a pretrained 3D foundation model (Sec.~\ref{sec:novel_view_aug}), \rev{encourages} geometry-aware visual representations through cross-view reconstruction (Sec.~\ref{sec:cross_view_repr}), and conditions the action policy on coarse relative viewpoint changes for policy-level robustness (Sec.~\ref{sec:policy_learning}).
Viewpoint augmentation and cross-view reconstruction are training-only components and are removed at inference time.}
\label{fig:overall}
\end{figure*}

\subsection{Multi-Camera Vision-Language-Action}
Another line of work develops robot policies that rely on multi-camera observations~\cite{bai2025learning, fang2025sam2act}, where the policy receives images from multiple external or wrist-mounted cameras~\cite{bu2025univla, liu2025hybridvla, liu2026mmada}. By providing broader visual coverage and richer spatial cues, these approaches often improve manipulation performance in complex scenes~\cite{james2020rlbench, liu2023libero, pumacay2024colosseum}. More broadly, prior work has improved robot policies through advances in policy architectures~\cite{chi2025diffusion, goyal2023rvt, goyal2024rvt, shridhar2023perceiver}, action generation~\cite{ling2020character, ren2026smash}, video generative modeling~\cite{jang2025dreamgen, kim2026cosmos, li2025unified}, reasoning~\cite{huang2025thinkact, wang2026vp, zhao2025cot}, and efficiency~\cite{shukor2025smolvla, wang2026vla, wen2025tinyvla}, leading to strong task-level performance across diverse benchmarks~\cite{nasiriany2024robocasa, pumacay2024colosseum}. Although multi-camera policies benefit from multiple views~\cite{abouzeid2025geoaware, heo2026anycamvla, liu2026activevla}, our work focuses on the monocular setting, which retains a more deployable single-camera interface and poses a greater challenge for viewpoint-robust policy learning. We therefore use multi-view knowledge only as training-time supervision, aiming to improve monocular VLA policies without changing the standard single-camera test-time setup.

\subsection{View-Robust and Geometry-Aware Policies}

Prior works~\cite{cho2025vr, pang2025reviwo, chen2024rovi} have shown that camera-based models are sensitive to viewpoint shifts, and recent efforts have studied viewpoint-robust perception from observations across diverse camera poses~\cite{chang2024unified, gao2024magicdrive3d, madan2021and, madan2021small}. Similar challenges arise in robot learning, where camera-based policies can fail under unseen viewpoints. Recent methods improve robustness through multi-view observations, camera-aware modeling, or viewpoint augmentation~\cite{cai2026beyond, jiang2025you, tian2024view}. \rev{In particular, VISTA~\cite{tian2024view} and RoboNVS~\cite{cai2026beyond} train with synthesized novel views and evaluate from a single view, and MV-MWM~\cite{seo2023multi} learns a multi-view masked autoencoder whose representation also supports single-view control.}
In parallel, recent work improves VLA systems by enhancing geometric scene understanding. These methods leverage pretrained 3D foundation models to inject 3D-aware priors or learn spatial representations for action prediction~\cite{abouzeid2025geoaware, li2025spatial, lin2025evo}. Some assume richer test-time observations, while the closest monocular setting, AnyCamVLA~\cite{heo2026anycamvla}, uses camera-aware test-time adaptation with known camera configurations. Our work shares the goal of improving viewpoint robustness through geometric grounding, but targets a stricter deployment regime: monocular VLA with only a single RGB observation and no camera pose information at test time. We use multi-view knowledge only during training, preserving the standard single-camera inference interface.

\section{Methodology}

\subsection{Preliminaries: Vision-Language-Action Model}
We consider the monocular VLA setting, a practical and broadly applicable formulation in which the policy must act from a single RGB observation $\mathbf{I}_t$. A typical VLA architecture consists of a pretrained Vision-Language Model (VLM) backbone coupled with an action decoding module. Given an input tuple $x_t = (\mathbf{I}_t, l, \mathbf{p}_t)$, comprising the current image, a language instruction, and the robot proprioceptive state, the VLM encodes the multimodal context at the current timestep. The resulting multimodal representations, denoted by $\mathbf{H}_t$, are then consumed by an action decoding module $f_{\mathrm{act}}$ to predict a chunk of $T$ future actions:
\begin{equation}
\hat{\mathbf{a}}_t^{1:T} = f_{\mathrm{act}}(\mathbf{H}_t)
\end{equation}
where $\hat{\mathbf{a}}_t^{1:T} \in \mathbb{R}^{T \times D}$ denotes the predicted control trajectory.

\subsection{Overall Framework of VM-VLA}
\label{sec:overall_framework}

Although monocular VLA offers an efficient interface, it is highly sensitive to viewpoint changes because the same scene and manipulation can appear different across camera poses. VM-VLA mitigates this by using synchronized multi-view observations as training-time spatial supervision while preserving monocular inference. At each training timestep $t$, we assume a multi-view image set $\mathcal{V}_t = \{\mathbf{I}_t^{(1)}, \mathbf{I}_t^{(2)}, \dots, \mathbf{I}_t^{(M)}\}$, where $\mathbf{I}_t^{(1)} = \mathbf{I}_t$ is the primary view and the remaining \rev{$M-1$ images are training-only auxiliary views with known camera poses relative to the primary view.} However, these finite views still sparsely sample the continuous camera-pose space and cannot exhaustively cover test-time viewpoints.

As shown in Fig.~\ref{fig:overall}, VM-VLA addresses this challenge through three complementary components. First, it enriches viewpoint diversity beyond the demonstrations through data-level viewpoint augmentation in Sec.~\ref{sec:novel_view_aug}. Second, it promotes viewpoint-consistent and geometry-aware scene understanding from monocular input through a representation-level objective in Sec.~\ref{sec:cross_view_repr}. Finally, it estimates the current camera viewpoint and conditions action prediction on it, enabling viewpoint-aware control while preserving the standard single-camera inference interface in Sec.~\ref{sec:policy_learning}. At test time, the policy uses only one RGB image, and evaluation considers camera placements unseen during training.

\subsection{Viewpoint Augmentation}
\label{sec:novel_view_aug}

We use viewpoint augmentation as a data-level strategy for viewpoint diversification, leveraging synchronized multi-view observations together with synthesized novel views.
Although multi-view observations provide richer viewpoint coverage than monocular demonstrations alone, they remain restricted to a finite set of discrete camera viewpoints. This can limit generalization to unseen camera placements, since the viewpoint space encountered at test time is continuous. To bridge this gap, we augment the visual input with synthesized novel views, exposing the VLA model to substantially broader viewpoint variation during training.

Given the training-time multi-view observations $\mathcal{V}_t$, we employ DA3~\cite{depthanything3}, a pretrained 3D foundation model, to reconstruct a scene point cloud. We then render a synthesized observation $\tilde{\mathbf{I}}_t$ by projecting the reconstructed point cloud to a virtual camera pose outside the observed view set $\mathcal{V}_t$. 
During training, the VLA model still receives only a single image as input. 
For each sample, the final visual input $\mathbf{I}_t^{\star}$ is sampled as
\begin{equation}
\mathbf{I}_t^{\star} \sim
\begin{cases}
\tilde{\mathbf{I}}_t, & \text{with probability } p, \\
\mathrm{Uniform}(\mathcal{V}_t), & \text{with probability } 1-p.
\end{cases}
\end{equation}
Thus, the policy receives a synthesized novel view with probability $p$ and otherwise one of the observed multi-view images. By leveraging a pretrained 3D foundation model, this augmentation yields geometrically grounded novel views that provide richer viewpoint variation during training. 

\subsection{Cross-View Reconstruction}
\label{sec:cross_view_repr}
Although data-level augmentation increases viewpoint diversity, it does not necessarily yield representations that capture the spatial structure needed for viewpoint-robust control. With only a single image as input, the model may handle appearance variations across views while still lacking an explicit understanding of the underlying scene geometry. As a result, the policy can remain dependent on view-specific visual cues rather than geometry-aware scene representations.

To promote geometry-aware representations, we introduce a cross-view reconstruction objective. Given the final visual input $\mathbf{I}_t^{\star}$, we extract the visual tokens from the final layer of the VLM, denoted by $\mathbf{Z}_t$. 
We then randomly sample a target view $\mathbf{I}_{\mathrm{target}}$ from the observed multi-view set $\mathcal{V}_t$ and obtain the relative pose transformation $\Delta \mathbf{P}_{\mathrm{tgt}}$ from $\mathbf{I}_{\mathrm{target}}$ frame to $\mathbf{I}_t^{\star}$ frame using their known camera poses. 
We encode $\Delta \mathbf{P}_{\mathrm{tgt}}$ with an MLP into a pose embedding $\mathbf{e}_{\mathrm{tgt}}$.

$\mathbf{e}_{\mathrm{tgt}}$ conditions a cross-view head $D_{\mathrm{cv}}$, a U-Net~\cite{ronneberger2015u} with AdaLN-conditioned convolutional blocks~\cite{peebles2023scalable}, to predict the target image:
\begin{equation}
\mathbf{e}_{\mathrm{tgt}} = \mathrm{MLP}(\Delta \mathbf{P}_{\mathrm{tgt}}), \qquad
\hat{\mathbf{I}}_{\mathrm{target}} = D_{\mathrm{cv}}(\mathbf{Z}_t, \mathbf{e}_{\mathrm{tgt}}).
\end{equation}
$\mathbf{e}_{\mathrm{tgt}}$ is injected into every stage of the U-Net, so that the target viewpoint is propagated consistently throughout the entire feature hierarchy.

We train the head with the auxiliary reconstruction loss
\begin{equation}
\mathcal{L}_{\mathrm{cv}} =
\|
\hat{\mathbf{I}}_{\mathrm{target}} - \mathbf{I}_{\mathrm{target}}
\|_1
+ \lambda_{P}\,\mathcal{L}_{\mathrm{LPIPS}}
(
\hat{\mathbf{I}}_{\mathrm{target}}, \mathbf{I}_{\mathrm{target}}
).
\label{eq:recon_loss}
\end{equation}

This auxiliary objective encourages visual tokens to predict alternative views of the same scene, promoting view-consistent spatial structure over viewpoint-specific appearance. The reconstruction head is removed at inference time, preserving the single-image VLA interface while improving viewpoint robustness and geometric grounding.

\begin{figure*}[t!]
\begin{center}
\includegraphics[width=.98\linewidth]{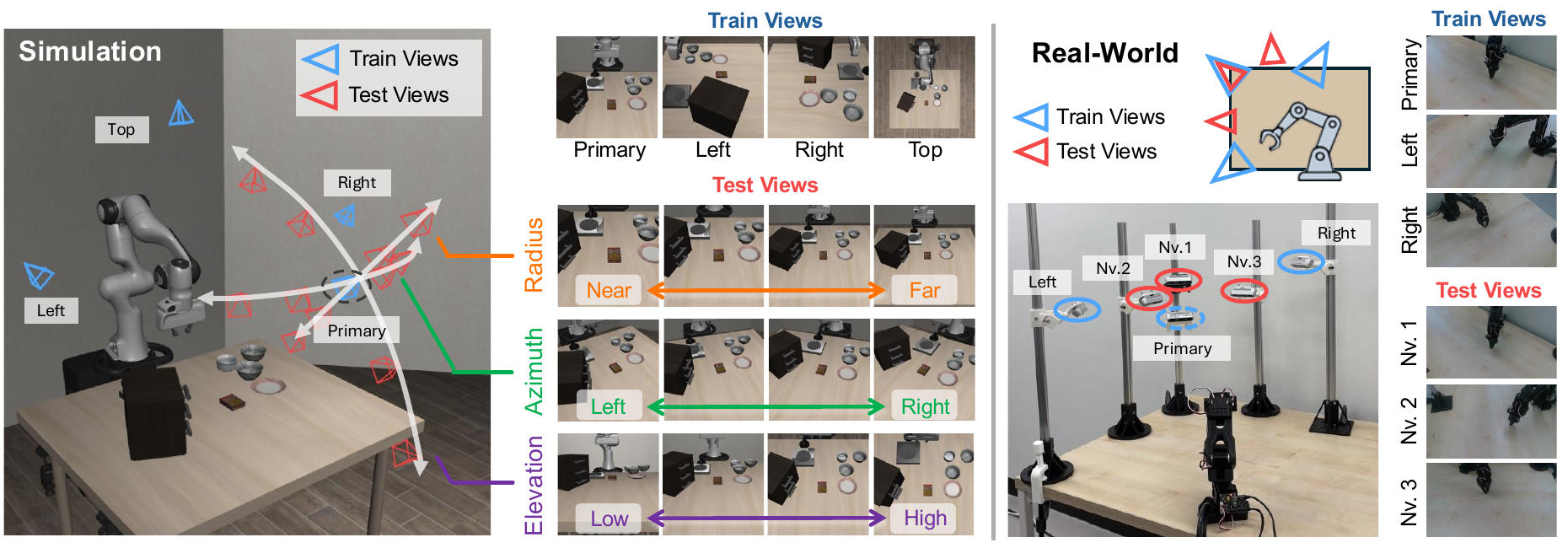}
\caption{\textbf{Novel-view experiment settings.}
In simulations (LIBERO and RLBench), we use left, right, and top auxiliary views in addition to the primary view during training, and evaluate viewpoint robustness by varying camera radius, azimuth, and elevation. In real-world experiments, we use two auxiliary views during training and evaluate the policy from three unseen camera viewpoints.}
\label{fig:novel_exp}
\end{center}
\end{figure*}

\begin{table*}[t]
\centering
{\small
\begin{tabular}{l|c|cc|c@{\hspace{7pt}}c@{\hspace{7pt}}c@{\hspace{7pt}}c|c@{\hspace{7pt}}c@{\hspace{7pt}}c@{\hspace{7pt}}c|c@{\hspace{7pt}}c@{\hspace{7pt}}c@{\hspace{7pt}}c}
\toprule
\multirow{3}{*}{Method}
& \multirow{3}{*}{\thead{Train \\ MV}}
& \multirow{3}{*}{\textbf{Orig.}}
& \multirow{3}{*}{\textbf{\thead{Nov. \\ Avg.}}}
& \multicolumn{12}{c}{Novel View Parameters} \\
\cmidrule{5-16}
& & &
& \multicolumn{4}{c|}{Radius (m)}
& \multicolumn{4}{c|}{Azimuth (deg)}
& \multicolumn{4}{c}{Elevation (deg)} \\
\cmidrule(lr){5-8}\cmidrule(lr){9-12}\cmidrule(lr){13-16}
& & &
& -0.3 & -0.15 & 0.15 & 0.3
& -30 & -15 & 15 & 30
& -30 & -15 & 15 & 30 \\
\midrule
OpenVLA~\shortcite{kim2024openvla}      & $\times$ & 76.5\se{0.6} & 1.3\se{0.2}  & 0.0 & 0.0  & 5.5  & 1.0  & 0.2  & 0.8  & 1.8  & 1.0  & 0.0 & 0.0  & 5.0  & 0.0 \\
SpatialVLA~\shortcite{qu2025spatialvla} & $\times$ & 78.1\se{0.7} & 3.4\se{0.3} & 0.0 & 0.5 & 19.5 & 3.5 & 0.8 & 1.8 & 2.0 & 2.5 & 1.0 & 2.8 & 5.8 & 1.0 \\
${\pi_{0.5}}^\dagger$~\shortcite{intelligence2025pi05} & $\times$ & 74.9\se{1.0} & 17.4\se{0.5} & 1.2 & 15.8 & 38.8 & 14.2 & 17.0 & 41.8 & 28.5 & 11.5 & 2.0 & 13.0 & 22.8 & 2.5 \\
\midrule
\rowcolor{gray!15} OpenVLA~\shortcite{kim2024openvla}      & $\checkmark$ & 69.8\se{1.0} & 4.5\se{0.3}  & 0.0 & 0.0  & 22.0 & 5.5  & 2.2  & 4.5  & 6.5  & 7.0  & 1.0 & 0.5  & 4.0  & 1.0 \\
\rowcolor{gray!15} SpatialVLA~\shortcite{qu2025spatialvla} & $\checkmark$ & 68.9\se{1.0} & 5.0\se{0.3}  & 0.2 & 0.2  & 28.2 & 3.5  & 5.8  & 7.8  & 2.0  & 1.8  & 1.0 & 3.2  & 5.8  & 0.8 \\
\rowcolor{gray!15} ${\pi_{0.5}}^\dagger$~\shortcite{intelligence2025pi05} & $\checkmark$ & 76.6\se{0.9} & 18.4\se{0.6} & 1.8 & 19.0 & 37.5 & 11.5 & 23.0 & 33.8 & 31.0 & 18.0 & 4.0 & 14.0 & 22.3 & 5.5 \\
\rowcolor{gray!15} \textbf{VM-VLA (Ours)} & $\checkmark$ & \textbf{84.6}\se{0.8} & \textbf{77.3}\se{0.6} & \textbf{73.8} & \textbf{78.8} & \textbf{82.3} & \textbf{78.0} & \textbf{76.3} & \textbf{77.3} & \textbf{78.8} & \textbf{74.8} & \textbf{73.3} & \textbf{77.5} & \textbf{81.3} & \textbf{75.3} \\
\bottomrule
\end{tabular}
}
\caption{\textbf{Performance on LIBERO averaged over the four suites.} ``Train MV'' indicates whether multi-view data is used during training. ``Orig.'' and ``Nov. Avg.'' denote success rates on the original view and the average across all novel view parameters, respectively. %
\rev{$\dagger$ denotes models fine-tuned from a released multi-camera configuration under our single-image protocol.} \rev{Standard errors are reported for Orig. and Nov. Avg.} Per-suite results are provided in \rev{Tab.~\ref{tab:libero_taskwise_detail}}.}
\label{tab:libero_overall_avg}
\end{table*}

\subsection{Pose-Aware Action Conditioning}
\label{sec:policy_learning}
Even with spatially grounded representations, action prediction can benefit from explicit awareness of the current viewpoint. Since the visual input $\mathbf{I}_t^{\star}$ may differ from the primary view, the same robot-frame motion can correspond to different image-space evidence across camera configurations. Without viewpoint awareness, the policy may rely on view-specific visual patterns and fail to recognize scene configurations that require the same action under a novel viewpoint. We therefore condition action prediction on the estimated relative camera configuration, helping the policy map viewpoint-dependent visual observations to consistent robot-frame actions. 

Directly regressing a continuous relative pose from a single image is challenging. We instead learn coarse but informative viewpoint relationships with respect to the fixed primary view. Let $\Delta \mathbf{P}_{\mathrm{pri}}$ denote the relative pose transformation from the primary view to the selected input view $\mathbf{I}_t^{\star}$. We discretize radius, azimuth, and elevation components of $\Delta \mathbf{P}_{\mathrm{pri}}$ into directional categories that indicate whether the selected input has moved in the positive, zero, or negative direction along each axis relative to the primary view.

To this end, we apply three lightweight viewpoint prediction heads $g_r, g_\theta, g_\phi$ to the designated VLM output tokens $\mathbf{h}_r$, $\mathbf{h}_\theta$, and $\mathbf{h}_\phi$, respectively, to predict the radial, azimuth, and elevation labels of $\Delta \mathbf{P}_{\mathrm{pri}}$.
Each head $g_k$ is implemented as a single linear classifier that maps the corresponding token to three class logits, and is trained with a per-axis cross-entropy loss summed over the three components:
\begin{equation}
\mathcal{L}_{\mathrm{pose}} =
\sum_{k \in \{r,\theta,\phi\}}
\mathrm{CE}\!\left(g_k(\mathbf{h}_k),\, c_k\right)
\label{eq:pose_ce}
\end{equation}
where $\mathrm{CE}(\cdot,\cdot)$ denotes the cross-entropy loss, and $c_r$, $c_\theta$, and $c_\phi$ are the ground-truth discrete labels for the radius, azimuth, and elevation components of $\Delta \mathbf{P}_{\mathrm{pri}}$, respectively. 

We then project the pose-aware hidden states into a policy-conditioning vector $\mathbf{u}_{\mathrm{pri}}$, which is injected into the action decoder:
\begin{equation}
\mathbf{u}_{\mathrm{pri}} = \mathrm{MLP}\!\left([\mathbf{h}_r,\, \mathbf{h}_\theta,\, \mathbf{h}_\phi]\right), \qquad
\hat{\mathbf{a}}_t^{1:T} = f_{\mathrm{act}}(\mathbf{H}_t, \mathbf{u}_{\mathrm{pri}}).
\end{equation}
By conditioning action generation on the predicted relative viewpoint, the policy can correctly interpret how image-space directions under the selected input view correspond to the underlying 3D action frame.

This is important because changes in camera viewpoint alter the mapping between apparent image-space directions and the corresponding robot-frame motions.

\subsection{Objective Function}

The overall training objective optimized in an end-to-end manner is
\begin{equation}
\mathcal{L}_{\mathrm{total}} =
\mathcal{L}_{\mathrm{action}}
+ \lambda_{\mathrm{cv}} \mathcal{L}_{\mathrm{cv}}
+ \lambda_{\mathrm{pose}} \mathcal{L}_{\mathrm{pose}},
\end{equation}
where $\lambda_{\mathrm{cv}}$ and $\lambda_{\mathrm{pose}}$ balance the auxiliary geometric objectives with the primary action learning loss.

\section{Experiments}

\begin{table*}[t]
\centering
\begin{tabular}{l|c|cc|cc|cc|cc}
\toprule
\multirow{3}{*}{Method} 
& \multirow{3}{*}{\thead{Train \\ Multi-view}} 
& \multirow{3}{*}{\textbf{Orig.}} 
& \multirow{3}{*}{\textbf{\thead{Nov. \\ Avg.}}} 
& \multicolumn{6}{c}{Novel View Parameters} \\
\cmidrule{5-10}
& & & 
& \multicolumn{2}{c|}{Radius (m)} 
& \multicolumn{2}{c|}{Azimuth (deg)} 
& \multicolumn{2}{c}{Elevation (deg)} \\
\cmidrule(lr){5-6}\cmidrule(lr){7-8}\cmidrule(lr){9-10}
& & & 
& -0.15 & 0.15 & -15 & 15 & -15 & 15 \\
\midrule
OpenVLA~\cite{kim2024openvla} & $\times$ & 45.4\se{3.1} & 13.0\se{1.9} & 14.0 & 28.0 & 8.0 & 10.0 & 14.0 & 4.0 \\
CogAct~\cite{li2024cogact}    & $\times$ & 57.2\se{3.1} & 10.3\se{1.8} & 12.0 & 18.0 & 16.0 & 10.0 & 2.0 & 4.0 \\
MoLeVLA~\cite{zhang2026mole}  & $\times$ & 60.8\se{3.1} & 11.7\se{1.9} & 10.0 & 6.0 & 20.0 & 14.0 & 8.0 & 12.0 \\
\cmidrule{1-10}
\rowcolor{gray!15}
OpenVLA~\cite{kim2024openvla} & $\checkmark$ & 44.4\se{3.1} & 17.0\se{2.2} & 20.0 & 24.0 & 10.0 & 26.0 & 14.0 & 8.0 \\
\rowcolor{gray!15}
CogAct~\cite{li2024cogact}    & $\checkmark$ & 54.4\se{3.2} & 16.7\se{2.2} & 32.0 & 24.0 & 14.0 & 16.0 & 4.0 & 10.0 \\
\rowcolor{gray!15}
MoLeVLA~\cite{zhang2026mole}  & $\checkmark$ & 58.0\se{3.1} & 18.7\se{2.3} & 34.0 & 32.0 & 14.0 & 16.0 & 6.0 & 10.0 \\
\rowcolor{gray!15}
\textbf{VM-VLA (Ours)} & $\checkmark$ & \textbf{62.4}\se{3.1} & \textbf{42.7}\se{2.9} & \textbf{48.0} & \textbf{44.0} & \textbf{38.0} & \textbf{48.0} & \textbf{22.0} & \textbf{56.0} \\
\bottomrule
\end{tabular}
\caption{\textbf{Performance comparison with existing VLA models across ten tasks in RLBench settings.} We report success rates averaged across ten tasks for each view setting. \rev{Standard errors are reported for Orig. and Nov. Avg.} Task-wise results are provided in \rev{Tab.~\ref{tab:rlbench_result_detail}}.}
\label{tab:rlbench_result_task_average}
\end{table*}
\subsection{Training Details}
Experiments were conducted on 4 NVIDIA H200 GPUs with a batch size of 64. The single-view RGB image was resized to $224 \times 224$ before being fed into the VLA model. We set $\lambda_{P} = 0.03$, $\lambda_{\mathrm{cv}} = 0.01$, and $\lambda_{\mathrm{pose}} = 0.01$. 
As the backbone policy, we use VLA-Adapter~\cite{wang2026vla} for LIBERO and real-world experiments, while OpenVLA~\cite{kim2024openvla} is adopted for RLBench to provide larger model capacity for multi-task learning. To ensure fair adaptation of each backbone, we follow its default training recipe. For baseline comparisons, we use the authors' pretrained models whenever available. Otherwise, we train the models using the authors' released training code. The sampling probability $p$ for using a synthesized novel view in constructing the visual input $\mathbf{I}_t^{\star}$ is set to 0.3. \rev{$M=4$ in simulation and $M=3$ in real-world experiments.}

\begin{figure}[t]
\centering
\includegraphics[width=\linewidth]{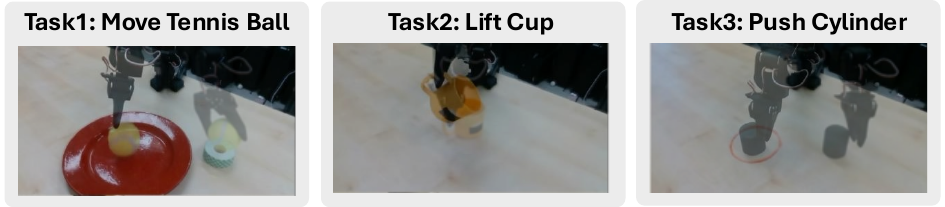}
\caption{\textbf{Real-world task examples.} The initial and final states are overlaid to illustrate each task objective. Additional task details are provided in \rev{Appendix~\ref{sec:detail_real}}.}
\label{fig:real_examples}
\end{figure}

\begin{table}[t]
\centering
\begin{tabular}{l|c|cc}
\toprule
Method
& \thead{Train \\ MV}
& \textbf{Orig.}
& \textbf{\thead{Nov. \\ Avg.}} \\
\midrule
OpenVLA~\cite{kim2024openvla}                      & $\times$ & 66.7 & 0.0 \\
${\pi_{0.5}}^\dagger$~\cite{intelligence2025pi05}  & $\times$ & 70.0 & 3.3 \\
\midrule
\rowcolor{gray!15} OpenVLA~\cite{kim2024openvla}                     & $\checkmark$ & 60.0 & 23.3 \\
\rowcolor{gray!15} ${\pi_{0.5}}^\dagger$~\cite{intelligence2025pi05} & $\checkmark$ & 70.0 & 25.6 \\
\rowcolor{gray!15} \textbf{VM-VLA (Ours)}                                   & $\checkmark$ & \textbf{86.7} & \textbf{77.8} \\
\bottomrule
\end{tabular}
\caption{\textbf{Real-world evaluation.} ``Orig.'' denotes the primary view used during data collection, and ``Nov. Avg.'' denotes the average performance across all novel views and the three tasks. %
\rev{$\dagger$: released multi-camera model fine-tuned with single-image input.} Task-wise results are provided in \rev{Tab.~\ref{tab:sup_real_world}}.}
\label{tab:real_world}
\end{table}

\subsection{Simulation Environments}
We evaluate our approach on two simulation benchmarks. LIBERO~\cite{liu2023libero} covers diverse language-conditioned manipulation tasks across four task suites. RLBench~\cite{james2020rlbench} provides a more challenging multi-task setting, where a single policy must generalize across diverse manipulation tasks. In all settings, training uses multi-view observations, while inference remains monocular. Fig.~\ref{fig:novel_exp} illustrates the train-time and test-time camera configurations. The auxiliary training views are selected to provide complementary workspace coverage from diverse viewpoints around the primary camera.

\subsection{Novel-view Evaluation}
We evaluate each model under the primary view and unseen novel views by varying camera radius, azimuth, and elevation relative to the primary view. The same trained model is evaluated on both original and novel views without modification. \rev{Here, ``unseen'' denotes camera poses that are not observed during training; these standard shifts lie within the range covered by viewpoint augmentation ($\pm 0.45$m and $\pm 45^\circ$), while Tab.~\ref{tab:extreme} evaluates larger shifts.} We consider two levels of viewpoint shifts: a moderate setting with $\pm 0.15$m and $\pm 15^\circ$, and a hard setting with $\pm 0.30$m and $\pm 30^\circ$. To keep the evaluation tractable, each novel-view configuration uses 20\% of the primary-view evaluation trials.

\begin{table}[!t]
\centering
\begin{tabular}{c|cccc|cc}
\toprule
\multirow{2}{*}{ID}
& \multirow{2}{*}{\thead{Train\\MV}}
& \multirow{2}{*}{\thead{View\\Aug.}}
& \multirow{2}{*}{\thead{CV\\Recon.}}
& \multirow{2}{*}{\thead{Pose\\Cond.}}
& \multicolumn{2}{c}{Avg.} \\
\cmidrule(lr){6-7}
& & & & & Orig. & Novel \\
\midrule
1 & $\times$     & $\times$     & $\times$     & $\times$     & 78.7 & 13.2 \\
2 & $\checkmark$ & $\times$     & $\times$     & $\times$     & 78.1 & 16.0 \\
3 & $\checkmark$ & $\checkmark$ & $\times$     & $\times$     & 75.1 & 51.7 \\
4 & $\checkmark$ & $\checkmark$ & $\checkmark$ & $\times$     & 81.6 & 71.2 \\
\rowcolor{gray!15}
5 & $\checkmark$ & $\checkmark$ & $\checkmark$ & $\checkmark$ & \textbf{84.6} & \textbf{77.3} \\
\bottomrule
\end{tabular}
\caption{\textbf{Ablation study of the proposed components.} ``View Aug.'', ``CV Recon.'', and ``Pose Cond.'' correspond to Secs.~\ref{sec:novel_view_aug}, \ref{sec:cross_view_repr}, and \ref{sec:policy_learning}, respectively. Success rates (\%) are averaged over the four LIBERO suites; per-suite results are provided in \rev{Tab.~\ref{tab:full_ablation_libero}}.}
\label{tab:ablation_libero}
\end{table}

\noindent
\textbf{LIBERO.}
For LIBERO, we evaluate both moderate and hard novel-view settings. Tab.~\ref{tab:libero_overall_avg} shows that VM-VLA achieves strong performance on both the original and novel-view evaluations averaged over the four suites. This suggests that the proposed multi-view training improves viewpoint robustness while maintaining strong performance across different tasks.

\begin{table*}[t]
\centering
{\small
\label{tab:libero_result_extreme}
\begin{tabular}{l|c|cc|cc|cccc|cc}
\toprule
\multirow{3}{*}{Method} 
& \multirow{3}{*}{\thead{Train \\ Multi-view}} 
& \multirow{3}{*}{\textbf{Orig.}}
& \multirow{3}{*}{\textbf{\thead{Novel \\ Avg.}}} 
& \multicolumn{8}{c}{Extreme Novel View Parameters} \\
\cmidrule{5-12}
& & & 
& \multicolumn{2}{c|}{Radius (m)} 
& \multicolumn{4}{c|}{Azimuth (deg)} 
& \multicolumn{2}{c}{Elevation (deg)} \\
\cmidrule{5-12}
& & & 
& -0.4 & 0.4 
& -120 & -60 & 60 & 120 
& 60 & 120 \\
\midrule

\rowcolor{gray!15}
OpenVLA~\cite{kim2024openvla}
& $\checkmark$
& 76.4
& 1.9
& 0.0 & 4.0
& 0.0 & 0.0 & 10.0 & 1.0
& 0.0 & 0.0 \\

\rowcolor{gray!15}
${\pi_{0.5}}^\dagger$~\cite{intelligence2025pi05}
& $\checkmark$
& 84.6
& 8.8
& 1.0 & 7.0
& 12.0 & 25.0 & 19.0 & 6.0
& 0.0 & 0.0 \\

\rowcolor{gray!15}
\textbf{VM-VLA (Ours)}
& \textbf{$\checkmark$}
& \textbf{93.4}
& \textbf{81.0}
& \textbf{86.0} & \textbf{82.0}
& \textbf{78.0} & \textbf{82.0} & \textbf{77.0} & \textbf{83.0}
& \textbf{81.0} & \textbf{79.0} \\

\bottomrule
\end{tabular}
}
\caption{\textbf{Extreme novel-view evaluation.} We report success rates under large viewpoint shifts\rev{, using the same LIBERO-Goal checkpoint as in Tab.~\ref{tab:libero_overall_avg} without retraining.} %
\rev{$\dagger$: released multi-camera model fine-tuned with single-image input.}}
\label{tab:extreme}
\end{table*}

\noindent
\textbf{RLBench.}
For RLBench, we report the moderate novel-view setting as the main protocol. Since RLBench requires a single model to handle diverse tasks, trajectories, and interaction patterns, this setting provides a challenging test of viewpoint robustness while keeping evaluation tractable. Tab.~\ref{tab:rlbench_result_task_average} shows that VM-VLA remains strong on the primary view and generalizes effectively to unseen camera configurations across radius, azimuth, and elevation changes. This demonstrates that VM-VLA improves viewpoint robustness even in a challenging multi-task setting.

\subsection{Real-world Experiments}
We evaluate real-world deployment using a LeRobot SO-101 robot with RealSense D435i cameras. 
The real-world evaluation consists of three manipulation tasks, as shown in Fig.~\ref{fig:real_examples}.
We collect 100 demonstrations per task and evaluate each policy for 10 trials per task under both the original camera view and unseen viewpoints.
\rev{This setting evaluates viewpoint robustness under realistic visual noise and verifies that the method transfers reliably to a real robot.}

The results in Tab.~\ref{tab:real_world} show that VM-VLA maintains strong performance on the original view while achieving improved robustness under novel viewpoints. 
\rev{These findings match the simulation results, suggesting that our training strategy improves viewpoint generalization in practical settings without changing the monocular inference interface.}

\subsection{Ablation Study}
Table~\ref{tab:ablation_libero} evaluates the contribution of each component. The monocular baseline performs worst under novel-view evaluation, highlighting its sensitivity to viewpoint changes. 
Training with multi-view images alone contributes little to novel-view performance, suggesting that simply exposing the model to a limited set of discrete views is insufficient for robust viewpoint generalization.
Viewpoint diversification more directly improves novel-view performance, but often comes with a trade-off in original-view performance across tasks. Cross-view reconstruction improves both original- and novel-view performance by encouraging geometry-aware multi-view representations, indicating that the learned multi-view knowledge improves the model’s overall capability, beyond robustness to perturbed viewpoints.
Finally, pose-aware action conditioning further improves performance, especially under novel-view settings, highlighting the importance of explicit viewpoint awareness. The full VM-VLA model improves both novel-view robustness and original-view performance by actively leveraging multi-view knowledge.

\begin{figure}[t]
\centering
\includegraphics[width=\linewidth]{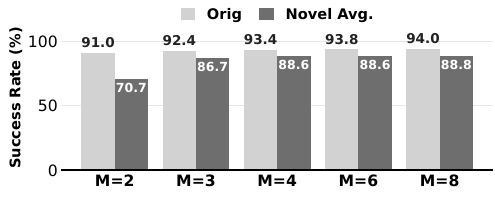}
\caption{\textbf{Ablation on the number of training views.} We vary the number of views used during training, where our default setup uses $M=4$ views.}
\label{fig:num_view}
\end{figure}

\subsection{Additional Analysis}

All experiments in this section use LIBERO Goal and evaluate both original and novel views.

\noindent
\textbf{Extreme Novel-view.}
To further evaluate viewpoint generalization, we test models under more extreme camera viewpoint shifts. 
The results are reported in Tab.~\ref{tab:extreme}. Despite the increased difficulty, VM-VLA maintains strong performance, demonstrating its robustness to large viewpoint changes.

\noindent
\textbf{Number of Training Views.}
Figure~\ref{fig:num_view} analyzes the effect of varying the number of training views used by VM-VLA, as described in Section~\ref{sec:overall_framework}. Since VM-VLA uses multi-view images only during training, the number of views can be flexibly adjusted, but using too many views increases data collection and training costs. We therefore vary the number of training views to study this trade-off. 
\rev{With only two views, limited viewpoint coverage weakens viewpoint diversification, cross-view reconstruction, and pose-aware conditioning, degrading novel-view performance.} Using three views substantially improves novel-view performance, while gains begin to saturate after four views. 
\rev{We therefore use four views by default to balance robustness and cost.}

\section{Conclusion}

We present VM-VLA, a Viewpoint-robust Monocular Vision-Language-Action framework that uses multi-view supervision during training to improve generalization to unseen camera viewpoints while preserving the standard single-camera inference interface. VM-VLA combines data-level viewpoint diversification, representation-level cross-view reconstruction, and policy-level pose-aware action conditioning. Together, these components encourage geometry-aware and viewpoint-consistent action generation.
Experiments on LIBERO, RLBench, and real-world robotic manipulation tasks show that VM-VLA consistently improves robustness to viewpoint shifts while maintaining strong performance on the original views. These results suggest that multi-view supervision is an effective training signal for monocular VLA policies deployed with a single camera.

% \section*{Acknowledgments}

\bibliography{aaai2027}

\begin{thebibliography}{56}
\providecommand{\natexlab}[1]{#1}

\bibitem[{Abouzeid et~al.(2025)Abouzeid, Mansour, Sun, Sun, and Song}]{abouzeid2025geoaware}
Abouzeid, A.; Mansour, M.; Sun, Q.; Sun, Z.; and Song, D. 2025.
\newblock Geoaware-vla: Implicit geometry aware vision-language-action model.
\newblock \emph{arXiv preprint arXiv:2509.14117}.

\bibitem[{Bai et~al.(2026)Bai, Wang, Liu, Luo, Wen, Dai, Chen, Chen, Liu, Li et~al.}]{bai2025learning}
Bai, Y.; Wang, Z.; Liu, Y.; Luo, K.; Wen, Y.; Dai, M.; Chen, W.; Chen, Z.; Liu, L.; Li, G.; et~al. 2026.
\newblock Learning to See and Act: Task-Aware Virtual View Exploration for Robotic Manipulation.
\newblock In \emph{CVPR}.

\bibitem[{Bjorck et~al.(2025)Bjorck, Casta{\~n}eda, Cherniadev, Da, Ding, Fan, Fang, Fox, Hu, Huang et~al.}]{bjorck2025gr00t}
Bjorck, J.; Casta{\~n}eda, F.; Cherniadev, N.; Da, X.; Ding, R.; Fan, L.; Fang, Y.; Fox, D.; Hu, F.; Huang, S.; et~al. 2025.
\newblock Gr00t n1: An open foundation model for generalist humanoid robots.
\newblock \emph{arXiv preprint arXiv:2503.14734}.

\bibitem[{Black et~al.(2025{\natexlab{a}})Black, Brown, Darpinian, Dhabalia, Driess, Esmail, Equi, Finn, Fusai et~al.}]{intelligence2025pi05}
Black, K.; Brown, N.; Darpinian, J.; Dhabalia, K.; Driess, D.; Esmail, A.; Equi, M.; Finn, C.; Fusai, N.; et~al. 2025{\natexlab{a}}.
\newblock {$\pi_{0.5}$: a Vision-Language-Action Model with Open-World Generalization}.
\newblock In \emph{CoRL}.

\bibitem[{Black et~al.(2025{\natexlab{b}})Black, Brown, Driess, Esmail, Equi, Finn, Fusai, Groom, Hausman, Ichter, Jakubczak, Jones, Ke, Levine, Li-Bell, Mothukuri, Nair, Pertsch, Shi, Tanner, Vuong, Walling, Wang, and Zhilinsky}]{black2024pi_0}
Black, K.; Brown, N.; Driess, D.; Esmail, A.; Equi, M.; Finn, C.; Fusai, N.; Groom, L.; Hausman, K.; Ichter, B.; Jakubczak, S.; Jones, T.; Ke, L.; Levine, S.; Li-Bell, A.; Mothukuri, M.; Nair, S.; Pertsch, K.; Shi, L.~X.; Tanner, J.; Vuong, Q.; Walling, A.; Wang, H.; and Zhilinsky, U. 2025{\natexlab{b}}.
\newblock $\pi$0: A Vision-Language-Action Flow Model for General Robot Control.
\newblock In \emph{RSS}.

\bibitem[{Brohan et~al.(2023)Brohan, Brown, Carbajal, Chebotar, Dabis, Finn, Gopalakrishnan, Hausman, Herzog, Hsu et~al.}]{brohan2022rt}
Brohan, A.; Brown, N.; Carbajal, J.; Chebotar, Y.; Dabis, J.; Finn, C.; Gopalakrishnan, K.; Hausman, K.; Herzog, A.; Hsu, J.; et~al. 2023.
\newblock Rt-1: Robotics transformer for real-world control at scale.
\newblock In \emph{RSS}.

\bibitem[{Bu et~al.(2025)Bu, Yang, Cai, Gao, Ren, Yao, Luo, and Li}]{bu2025univla}
Bu, Q.; Yang, Y.; Cai, J.; Gao, S.; Ren, G.; Yao, M.; Luo, P.; and Li, H. 2025.
\newblock Univla: Learning to act anywhere with task-centric latent actions.
\newblock In \emph{RSS}.

\bibitem[{Cai et~al.(2026)Cai, Liang, Li, Weng, Zhang, Lin, Chen, Zhang, Mao, Xu et~al.}]{cai2026beyond}
Cai, B.; Liang, Q.; Li, J.; Weng, S.; Zhang, Z.; Lin, T.; Chen, X.; Zhang, W.; Mao, J.; Xu, W.; et~al. 2026.
\newblock Beyond Viewpoint Generalization: What Multi-View Demonstrations Offer and How to Synthesize Them for Robot Manipulation?
\newblock \emph{arXiv preprint arXiv:2603.26757}.

\bibitem[{Chang et~al.(2024)Chang, Lee, Kim, Kim, Lee, Ji, Jang, and Kim}]{chang2024unified}
Chang, G.; Lee, J.; Kim, D.; Kim, J.; Lee, D.; Ji, D.; Jang, S.; and Kim, S. 2024.
\newblock Unified domain generalization and adaptation for multi-view 3d object detection.
\newblock \emph{NeurIPS}, 37: 58498--58524.

\bibitem[{Chen et~al.(2024)Chen, Xu, Dharmarajan, Irshad, Cheng, Keutzer, Tomizuka, Vuong, and Goldberg}]{chen2024rovi}
Chen, L.~Y.; Xu, C.; Dharmarajan, K.; Irshad, M.~Z.; Cheng, R.; Keutzer, K.; Tomizuka, M.; Vuong, Q.; and Goldberg, K. 2024.
\newblock Rovi-aug: Robot and viewpoint augmentation for cross-embodiment robot learning.
\newblock In \emph{CoRL}.

\bibitem[{Chi et~al.(2025)Chi, Xu, Feng, Cousineau, Du, Burchfiel, Tedrake, and Song}]{chi2025diffusion}
Chi, C.; Xu, Z.; Feng, S.; Cousineau, E.; Du, Y.; Burchfiel, B.; Tedrake, R.; and Song, S. 2025.
\newblock Diffusion policy: Visuomotor policy learning via action diffusion.
\newblock \emph{The International Journal of Robotics Research}, 44(10-11): 1684--1704.

\bibitem[{Cho et~al.(2025)Cho, Kang, Lee, Yang, Park, Jung, and Yoon}]{cho2025vr}
Cho, H.; Kang, J.-Y.; Lee, G.; Yang, H.; Park, H.; Jung, S.; and Yoon, K.-J. 2025.
\newblock VR-Drive: Viewpoint-Robust End-to-End Driving with Feed-Forward 3D Gaussian Splatting.
\newblock In \emph{NeurIPS}.

\bibitem[{Fang et~al.(2025)Fang, Grotz, Pumacay, Wang, Fox, Krishna, and Duan}]{fang2025sam2act}
Fang, H.; Grotz, M.; Pumacay, W.; Wang, Y.~R.; Fox, D.; Krishna, R.; and Duan, J. 2025.
\newblock Sam2act: Integrating visual foundation model with a memory architecture for robotic manipulation.
\newblock In \emph{ICML}.

\bibitem[{Fei et~al.(2025)Fei, Wang, Shi, Dai, Cai, Qian, Ji, He, Zhang, Fei et~al.}]{fei2025libero}
Fei, S.; Wang, S.; Shi, J.; Dai, Z.; Cai, J.; Qian, P.; Ji, L.; He, X.; Zhang, S.; Fei, Z.; et~al. 2025.
\newblock Libero-plus: In-depth robustness analysis of vision-language-action models.
\newblock \emph{arXiv preprint arXiv:2510.13626}.

\bibitem[{Furgale, Rehder, and Siegwart(2013)}]{furgale2013unified}
Furgale, P.; Rehder, J.; and Siegwart, R. 2013.
\newblock Unified temporal and spatial calibration for multi-sensor systems.
\newblock In \emph{IROS}, 1280--1286.

\bibitem[{Gao et~al.(2024)Gao, Chen, Li, Hong, Li, and Xu}]{gao2024magicdrive3d}
Gao, R.; Chen, K.; Li, Z.; Hong, L.; Li, Z.; and Xu, Q. 2024.
\newblock Magicdrive3d: Controllable 3d generation for any-view rendering in street scenes.
\newblock \emph{arXiv preprint arXiv:2405.14475}.

\bibitem[{Goyal et~al.(2024)Goyal, Blukis, Xu, Guo, Chao, and Fox}]{goyal2024rvt}
Goyal, A.; Blukis, V.; Xu, J.; Guo, Y.; Chao, Y.-W.; and Fox, D. 2024.
\newblock Rvt-2: Learning precise manipulation from few demonstrations.
\newblock In \emph{RSS}.

\bibitem[{Goyal et~al.(2023)Goyal, Xu, Guo, Blukis, Chao, and Fox}]{goyal2023rvt}
Goyal, A.; Xu, J.; Guo, Y.; Blukis, V.; Chao, Y.-W.; and Fox, D. 2023.
\newblock Rvt: Robotic view transformer for 3d object manipulation.
\newblock In \emph{CoRL}, 694--710. PMLR.

\bibitem[{Heo et~al.(2026)Heo, Woo, Kim, Kim, Lee, Lee, and Kim}]{heo2026anycamvla}
Heo, H.; Woo, S.; Kim, S.~M.; Kim, J.; Lee, J.; Lee, Y.; and Kim, Y.~M. 2026.
\newblock AnyCamVLA: Zero-Shot Camera Adaptation for Viewpoint Robust Vision-Language-Action Models.
\newblock \emph{arXiv preprint arXiv:2603.05868}.

\bibitem[{Huang et~al.(2025)Huang, Wu, Chen, Wang, and Yang}]{huang2025thinkact}
Huang, C.-P.; Wu, Y.-H.; Chen, M.-H.; Wang, Y.-C.~F.; and Yang, F.-E. 2025.
\newblock Thinkact: Vision-language-action reasoning via reinforced visual latent planning.
\newblock In \emph{NeurIPS}.

\bibitem[{James et~al.(2020)James, Ma, Arrojo, and Davison}]{james2020rlbench}
James, S.; Ma, Z.; Arrojo, D.~R.; and Davison, A.~J. 2020.
\newblock Rlbench: The robot learning benchmark \& learning environment.
\newblock \emph{IEEE Robotics and Automation Letters}, 5(2): 3019--3026.

\bibitem[{Jang et~al.(2025)Jang, Ye, Lin, Xiang, Bjorck, Fang, Hu, Huang, Kundalia, Lin et~al.}]{jang2025dreamgen}
Jang, J.; Ye, S.; Lin, Z.; Xiang, J.; Bjorck, J.; Fang, Y.; Hu, F.; Huang, S.; Kundalia, K.; Lin, Y.-C.; et~al. 2025.
\newblock Dreamgen: Unlocking generalization in robot learning through video world models.
\newblock In \emph{CoRL}.

\bibitem[{Jiang et~al.(2025)Jiang, Ji, Tan, Fang, Bhattad, Guizilini, and Walter}]{jiang2025you}
Jiang, T.; Ji, J.; Tan, X.; Fang, J.; Bhattad, A.; Guizilini, V.; and Walter, M.~R. 2025.
\newblock Do You Know Where Your Camera Is? View-Invariant Policy Learning with Camera Conditioning.
\newblock \emph{arXiv preprint arXiv:2510.02268}.

\bibitem[{Kim et~al.(2026)Kim, Gao, Lin, Lin, Ge, Lam, Liang, Song, Liu, Finn et~al.}]{kim2026cosmos}
Kim, M.~J.; Gao, Y.; Lin, T.-Y.; Lin, Y.-C.; Ge, Y.; Lam, G.; Liang, P.; Song, S.; Liu, M.-Y.; Finn, C.; et~al. 2026.
\newblock Cosmos policy: Fine-tuning video models for visuomotor control and planning.
\newblock In \emph{ICLR}.

\bibitem[{Kim et~al.(2024)Kim, Pertsch, Karamcheti, Xiao, Balakrishna, Nair, Rafailov, Foster, Lam, Sanketi et~al.}]{kim2024openvla}
Kim, M.~J.; Pertsch, K.; Karamcheti, S.; Xiao, T.; Balakrishna, A.; Nair, S.; Rafailov, R.; Foster, E.; Lam, G.; Sanketi, P.; et~al. 2024.
\newblock Openvla: An open-source vision-language-action model.
\newblock In \emph{CoRL}.

\bibitem[{Li et~al.(2026)Li, Song, Zhao, Wang, Ding, Wang, Zeng, and Li}]{li2025spatial}
Li, F.; Song, W.; Zhao, H.; Wang, J.; Ding, P.; Wang, D.; Zeng, L.; and Li, H. 2026.
\newblock Spatial forcing: Implicit spatial representation alignment for vision-language-action model.
\newblock In \emph{ICLR}.

\bibitem[{Li et~al.(2024)Li, Liang, Wang, Luo, Chen, Liao, Wei, Deng, Xu, Zhang et~al.}]{li2024cogact}
Li, Q.; Liang, Y.; Wang, Z.; Luo, L.; Chen, X.; Liao, M.; Wei, F.; Deng, Y.; Xu, S.; Zhang, Y.; et~al. 2024.
\newblock Cogact: A foundational vision-language-action model for synergizing cognition and action in robotic manipulation.
\newblock \emph{arXiv preprint arXiv:2411.19650}.

\bibitem[{Li et~al.(2025)Li, Gao, Sadigh, and Song}]{li2025unified}
Li, S.; Gao, Y.; Sadigh, D.; and Song, S. 2025.
\newblock Unified video action model.
\newblock In \emph{RSS}.

\bibitem[{Lin et~al.(2026)Lin, Chen, Liew, Chen, Li, Shi, Feng, and Kang}]{depthanything3}
Lin, H.; Chen, S.; Liew, J.~H.; Chen, D.~Y.; Li, Z.; Shi, G.; Feng, J.; and Kang, B. 2026.
\newblock Depth Anything 3: Recovering the visual space from any views.
\newblock In \emph{ICLR}.

\bibitem[{Lin et~al.(2025{\natexlab{a}})Lin, Liang, Lin, Jingzhi, Jiao, Li, Ma, Liu, Zhao, Zhuang et~al.}]{lin2025echovla}
Lin, M.; Liang, X.; Lin, B.; Jingzhi, L.; Jiao, Z.; Li, K.; Ma, Y.; Liu, Y.; Zhao, S.; Zhuang, Y.; et~al. 2025{\natexlab{a}}.
\newblock EchoVLA: Robotic Vision-Language-Action Model with Synergistic Declarative Memory for Mobile Manipulation.
\newblock \emph{arXiv preprint arXiv:2511.18112}.

\bibitem[{Lin et~al.(2025{\natexlab{b}})Lin, Li, Zhong, Zou, Du, Liu, Gu, and Zhao}]{lin2025evo}
Lin, T.; Li, G.; Zhong, Y.; Zou, Y.; Du, Y.; Liu, J.; Gu, E.; and Zhao, B. 2025{\natexlab{b}}.
\newblock Evo-0: Vision-language-action model with implicit spatial understanding.
\newblock \emph{arXiv preprint arXiv:2507.00416}.

\bibitem[{Ling et~al.(2020)Ling, Zinno, Cheng, and Van De~Panne}]{ling2020character}
Ling, H.~Y.; Zinno, F.; Cheng, G.; and Van De~Panne, M. 2020.
\newblock Character controllers using motion vaes.
\newblock \emph{ACM Transactions on Graphics (TOG)}, 39(4): 40--1.

\bibitem[{Liu et~al.(2023)Liu, Zhu, Gao, Feng, Liu, Zhu, and Stone}]{liu2023libero}
Liu, B.; Zhu, Y.; Gao, C.; Feng, Y.; Liu, Q.; Zhu, Y.; and Stone, P. 2023.
\newblock Libero: Benchmarking knowledge transfer for lifelong robot learning.
\newblock \emph{NeurIPS}, 36: 44776--44791.

\bibitem[{Liu et~al.(2026{\natexlab{a}})Liu, Chen, An, Liu, Zhang, Gu, Li, Guo, Chen, Liu et~al.}]{liu2025hybridvla}
Liu, J.; Chen, H.; An, P.; Liu, Z.; Zhang, R.; Gu, C.; Li, X.; Guo, Z.; Chen, S.; Liu, M.; et~al. 2026{\natexlab{a}}.
\newblock Hybridvla: Collaborative diffusion and autoregression in a unified vision-language-action model.
\newblock In \emph{ICLR}.

\bibitem[{Liu et~al.(2026{\natexlab{b}})Liu, Ding, Jiang, Wang, Song, Lin, Zhao, Zhang, Zhuang, Zhao et~al.}]{liu2026mmada}
Liu, Y.; Ding, P.; Jiang, T.; Wang, X.; Song, W.; Lin, M.; Zhao, H.; Zhang, H.; Zhuang, Z.; Zhao, W.; et~al. 2026{\natexlab{b}}.
\newblock MMaDA-VLA: Large Diffusion Vision-Language-Action Model with Unified Multi-Modal Instruction and Generation.
\newblock \emph{arXiv preprint arXiv:2603.25406}.

\bibitem[{Liu et~al.(2026{\natexlab{c}})Liu, Gu, Wang, Xue, and Fu}]{liu2026activevla}
Liu, Z.; Gu, Y.; Wang, Y.; Xue, X.; and Fu, Y. 2026{\natexlab{c}}.
\newblock ActiveVLA: Injecting Active Perception into Vision-Language-Action Models for Precise 3D Robotic Manipulation.
\newblock In \emph{CVPR}.

\bibitem[{Madan et~al.(2022)Madan, Henry, Dozier, Ho, Bhandari, Sasaki, Durand, Pfister, and Boix}]{madan2021and}
Madan, S.; Henry, T.; Dozier, J.; Ho, H.; Bhandari, N.; Sasaki, T.; Durand, F.; Pfister, H.; and Boix, X. 2022.
\newblock When and how CNNs generalize to outof-distribution category-viewpoint combinations.
\newblock \emph{Nature Machine Intelligence}, 4.

\bibitem[{Madan et~al.(2021)Madan, Sasaki, Li, Boix, and Pfister}]{madan2021small}
Madan, S.; Sasaki, T.; Li, T.-M.; Boix, X.; and Pfister, H. 2021.
\newblock Small in-distribution changes in 3d perspective and lighting fool both cnns and transformers.
\newblock \emph{arXiv preprint arXiv:2106.16198}, 3.

\bibitem[{Nasiriany et~al.(2024)Nasiriany, Maddukuri, Zhang, Parikh, Lo, Joshi, Mandlekar, and Zhu}]{nasiriany2024robocasa}
Nasiriany, S.; Maddukuri, A.; Zhang, L.; Parikh, A.; Lo, A.; Joshi, A.; Mandlekar, A.; and Zhu, Y. 2024.
\newblock Robocasa: Large-scale simulation of household tasks for generalist robots.
\newblock In \emph{RSS}.

\bibitem[{{Octo Model Team} et~al.(2024){Octo Model Team}, Ghosh, Walke, Pertsch, Black, Mees, Dasari, Hejna, Kreiman, Xu et~al.}]{team2024octo}
{Octo Model Team}; Ghosh, D.; Walke, H.; Pertsch, K.; Black, K.; Mees, O.; Dasari, S.; Hejna, J.; Kreiman, T.; Xu, C.; et~al. 2024.
\newblock Octo: An open-source generalist robot policy.
\newblock In \emph{RSS}.

\bibitem[{O’Neill et~al.(2024)O’Neill, Rehman, Maddukuri, Gupta, Padalkar, Lee, Pooley, Gupta, Mandlekar, Jain et~al.}]{o2024open}
O’Neill, A.; Rehman, A.; Maddukuri, A.; Gupta, A.; Padalkar, A.; Lee, A.; Pooley, A.; Gupta, A.; Mandlekar, A.; Jain, A.; et~al. 2024.
\newblock Open x-embodiment: Robotic learning datasets and rt-x models.
\newblock In \emph{ICRA}, 6892--6903. IEEE.

\bibitem[{Pang et~al.(2025)Pang, Tang, Li, Tang, Cai, Zhang, Niu, Sugiyama, and Yu}]{pang2025reviwo}
Pang, J.-C.; Tang, N.; Li, K.; Tang, Y.; Cai, X.-Q.; Zhang, Z.-Y.; Niu, G.; Sugiyama, M.; and Yu, Y. 2025.
\newblock Learning View-invariant World Models for Visual Robotic Manipulation.
\newblock In \emph{ICLR}.

\bibitem[{Peebles and Xie(2023)}]{peebles2023scalable}
Peebles, W.; and Xie, S. 2023.
\newblock Scalable diffusion models with transformers.
\newblock In \emph{ICCV}, 4195--4205.

\bibitem[{Pumacay et~al.(2024)Pumacay, Singh, Duan, Krishna, Thomason, and Fox}]{pumacay2024colosseum}
Pumacay, W.; Singh, I.; Duan, J.; Krishna, R.; Thomason, J.; and Fox, D. 2024.
\newblock The colosseum: A benchmark for evaluating generalization for robotic manipulation.
\newblock In \emph{RSS}.

\bibitem[{Qu et~al.(2025)Qu, Song, Chen, Yao, Ye, Ding, Wang, Gu, Zhao, Wang et~al.}]{qu2025spatialvla}
Qu, D.; Song, H.; Chen, Q.; Yao, Y.; Ye, X.; Ding, Y.; Wang, Z.; Gu, J.; Zhao, B.; Wang, D.; et~al. 2025.
\newblock Spatialvla: Exploring spatial representations for visual-language-action model.
\newblock In \emph{RSS}.

\bibitem[{Ren et~al.(2026)Ren, Li, Zhang, Fu, Jiang, Pan, Zeng, Huang, Guo, Lu et~al.}]{ren2026smash}
Ren, J.; Li, Y.; Zhang, K.; Fu, P.; Jiang, H.; Pan, Y.; Zeng, G.; Huang, T.; Guo, W.; Lu, P.; et~al. 2026.
\newblock SMASH: Mastering Scalable Whole-Body Skills for Humanoid Ping-Pong with Egocentric Vision.
\newblock \emph{arXiv preprint arXiv:2604.01158}.

\bibitem[{Ronneberger, Fischer, and Brox(2015)}]{ronneberger2015u}
Ronneberger, O.; Fischer, P.; and Brox, T. 2015.
\newblock U-net: Convolutional networks for biomedical image segmentation.
\newblock In \emph{MICCAI}, 234--241. Springer.

\bibitem[{Seo et~al.(2023)Seo, Kim, James, Lee, Shin, and Abbeel}]{seo2023multi}
Seo, Y.; Kim, J.; James, S.; Lee, K.; Shin, J.; and Abbeel, P. 2023.
\newblock Multi-View Masked World Models for Visual Robotic Manipulation.
\newblock In \emph{ICML}, 30613--30632. PMLR.

\bibitem[{Shridhar, Manuelli, and Fox(2023)}]{shridhar2023perceiver}
Shridhar, M.; Manuelli, L.; and Fox, D. 2023.
\newblock Perceiver-actor: A multi-task transformer for robotic manipulation.
\newblock In \emph{CoRL}, 785--799. PMLR.

\bibitem[{Shukor et~al.(2025)Shukor, Aubakirova, Capuano, Kooijmans, Palma, Zouitine, Aractingi, Pascal, Russi, Marafioti et~al.}]{shukor2025smolvla}
Shukor, M.; Aubakirova, D.; Capuano, F.; Kooijmans, P.; Palma, S.; Zouitine, A.; Aractingi, M.; Pascal, C.; Russi, M.; Marafioti, A.; et~al. 2025.
\newblock Smolvla: A vision-language-action model for affordable and efficient robotics.
\newblock \emph{arXiv preprint arXiv:2506.01844}.

\bibitem[{Tian et~al.(2024)Tian, Wulfe, Sargent, Liu, Zakharov, Guizilini, and Wu}]{tian2024view}
Tian, S.; Wulfe, B.; Sargent, K.; Liu, K.; Zakharov, S.; Guizilini, V.; and Wu, J. 2024.
\newblock View-invariant policy learning via zero-shot novel view synthesis.
\newblock In \emph{CoRL}.

\bibitem[{Wang et~al.(2026{\natexlab{a}})Wang, Ding, Li, Cui, Ge, Tong, Song, Zhao, Zhao, Hou et~al.}]{wang2026vla}
Wang, Y.; Ding, P.; Li, L.; Cui, C.; Ge, Z.; Tong, X.; Song, W.; Zhao, H.; Zhao, W.; Hou, P.; et~al. 2026{\natexlab{a}}.
\newblock Vla-adapter: An effective paradigm for tiny-scale vision-language-action model.
\newblock In \emph{AAAI}, volume~40, 18638--18646.

\bibitem[{Wang et~al.(2026{\natexlab{b}})Wang, Chen, Liu, Ye, Chen, Lu, Liu, and Jia}]{wang2026vp}
Wang, Z.; Chen, Y.; Liu, Y.; Ye, J.; Chen, P.; Lu, C.; Liu, S.; and Jia, J. 2026{\natexlab{b}}.
\newblock VP-VLA: Visual Prompting as an Interface for Vision-Language-Action Models.
\newblock \emph{arXiv preprint arXiv:2603.22003}.

\bibitem[{Wen et~al.(2025)Wen, Zhu, Li, Zhu, Tang, Wu, Xu, Liu, Cheng, Shen et~al.}]{wen2025tinyvla}
Wen, J.; Zhu, Y.; Li, J.; Zhu, M.; Tang, Z.; Wu, K.; Xu, Z.; Liu, N.; Cheng, R.; Shen, C.; et~al. 2025.
\newblock Tinyvla: Towards fast, data-efficient vision-language-action models for robotic manipulation.
\newblock \emph{IEEE Robotics and Automation Letters}.

\bibitem[{Zhang et~al.(2026)Zhang, Dong, Zhang, Heng, Chi, Dai, Du, Wang, Du, and Zhang}]{zhang2026mole}
Zhang, R.; Dong, M.; Zhang, Y.; Heng, L.; Chi, X.; Dai, G.; Du, L.; Wang, D.; Du, Y.; and Zhang, S. 2026.
\newblock Mole-vla: Dynamic layer-skipping vision language action model via mixture-of-layers for efficient robot manipulation.
\newblock In \emph{AAAI}, volume~40, 18764--18772.

\bibitem[{Zhao et~al.(2025)Zhao, Lu, Kim, Fu, Zhang, Wu, Li, Ma, Han, Finn et~al.}]{zhao2025cot}
Zhao, Q.; Lu, Y.; Kim, M.~J.; Fu, Z.; Zhang, Z.; Wu, Y.; Li, Z.; Ma, Q.; Han, S.; Finn, C.; et~al. 2025.
\newblock Cot-vla: Visual chain-of-thought reasoning for vision-language-action models.
\newblock In \emph{CVPR}, 1702--1713.

\end{thebibliography}

\clearpage
\onecolumn
\appendix
\renewcommand{\thetable}{S\arabic{table}}
\renewcommand{\thefigure}{S\arabic{figure}}
\setcounter{table}{0}
\setcounter{figure}{0}

\begin{center}
{\LARGE\bf Appendix}
\end{center}

\noindent
This appendix is organized as follows:
\begin{itemize}
    \item Section~\ref{sec:sup_implementation_details} details the novel-view evaluation protocol and VM-VLA implementation.
    \item Section~\ref{sec:simulation_bench} summarizes the LIBERO and RLBench evaluation settings.
    \item Section~\ref{sec:detail_baseline} describes the training and adaptation of the baseline methods.
    \item Section~\ref{sec:detail_real} presents the real-world setup, data collection, and evaluation protocol.
    \item Section~\ref{sec:additional_analysis} provides additional analyses of viewpoint augmentation and robustness.
    \item Section~\ref{sec:taskwise} reports detailed task-wise simulation and real-world results.
\end{itemize}

\section{Implementation Details}
\label{sec:sup_implementation_details}

\subsection{Novel-view Evaluation}

We provide additional details on the novel-view evaluation protocol used in simulation. We define camera viewpoints using a spherical coordinate system whose origin is the workspace center. The primary camera defines the reference viewpoint, and novel camera poses are generated by perturbing one spherical component at a time relative to this reference. Specifically, the radius controls the distance between the camera and the workspace center, the azimuth controls horizontal rotation around the workspace, and the elevation controls the vertical viewing angle. We vary these components independently to isolate the effect of each type of viewpoint shift.

For all novel-view configurations, the camera intrinsics are kept fixed, and the camera orientation is adjusted with a look-at constraint so that the camera always points toward the workspace center. The trained policy is evaluated directly from the resulting RGB observation without any fine-tuning, recalibration, or modification to the model. These novel-view configurations are not used during training and differ from the discrete primary and auxiliary views used for multi-view supervision. To reduce simulation cost, each novel-view configuration is evaluated using 20\% of the trials used for the original primary-view evaluation.

\subsection{VM-VLA}

\noindent
\rev{\textbf{Training Cameras.}
In simulation, the three auxiliary training cameras are placed at fixed offsets from the primary camera in the same workspace-centered spherical coordinate system, as listed in Tab.~\ref{tab:train_cam} for LIBERO and RLBench. These poses differ from all evaluation viewpoints.}

\begin{table}[h]
\centering
\ifshowchanges\color{red}\fi
\begin{tabular}{llccc}
\toprule
Benchmark & Camera & $\Delta r$ & $\Delta$azimuth & $\Delta$elevation \\
\midrule
\multirow{3}{*}{LIBERO}  & Left  & 0 & $-90^\circ$ & 0 \\
        & Right & 0 & $+90^\circ$ & 0 \\
        & Top   & $+1.14$\,m & 0 & $+37.4^\circ$ \\
\midrule
\multirow{3}{*}{RLBench} & Left  & 0 & $-90^\circ$ & $-26.6^\circ$ \\
        & Right & 0 & $+90^\circ$ & $-26.6^\circ$ \\
        & Top   & 0 & 0 & $+53.0^\circ$ \\
\bottomrule
\end{tabular}
\caption{\rev{\textbf{Auxiliary training camera poses in simulation.} Each pose is given as an offset from the primary camera.}}
\label{tab:train_cam}
\end{table}

\noindent
\textbf{Viewpoint Augmentation.}
For viewpoint augmentation, we sample synthetic camera poses using the same workspace-centered spherical coordinate system as in the novel-view evaluation. Unlike the factor-wise novel-view evaluation, where each component is varied independently, augmentation poses are generated by jointly sampling radius, azimuth, and elevation to form complete random camera poses. To expose the policy to a broader range of viewpoints than those used for evaluation, we set the sampling range of each spherical component to 150\% of the corresponding test-time perturbation range. The camera intrinsics are kept fixed, and the camera orientation follows a look-at constraint toward the workspace center. The pretrained 3D geometry model~\cite{depthanything3} used to synthesize novel views is kept frozen and used only during training.

\noindent
\textbf{Cross-view Reconstruction.}
The cross-view reconstruction head is used only as an auxiliary training objective and is removed at inference time. The target view $\mathbf{I}_{\mathrm{target}}$ is uniformly sampled from the observed multi-view set $\mathcal{V}_t$.

\noindent
\textbf{Pose-Aware Action Conditioning.}
For the discrete relative viewpoint labels in Eq.~\ref{eq:pose_ce}, we define the zero-offset category using a tolerance around the primary view. Specifically, a relative radius change is labeled as zero if its magnitude is within 4\% of the distance from the workspace center to the primary camera. For azimuth and elevation, relative changes within $12^\circ$ of the primary view are labeled as zero. Offsets larger than these thresholds are assigned to the positive or negative category according to their direction relative to the primary view.

\section{Simulation Benchmarks}
\label{sec:simulation_bench}

\noindent
\textbf{LIBERO.}
The LIBERO benchmark~\cite{liu2023libero} covers diverse language-conditioned manipulation tasks across \textit{Spatial}, \textit{Object}, \textit{Goal}, and \textit{Long} suites. We use it to evaluate viewpoint robustness across task families, with 50 trials per task.

\noindent
\textbf{RLBench.}
Following prior work~\cite{zhang2026mole}, we evaluate on RLBench~\cite{james2020rlbench} as a multi-task generalization benchmark, where a single policy must handle diverse tabletop manipulation tasks with different motion trajectories and interaction patterns. We use it to assess viewpoint robustness across varied manipulation behaviors, \rev{on ten tasks} with 25 trials per task. \rev{For training, we use the same demonstrations as prior work~\cite{zhang2026mole}, with 100 demonstrations per task.}

\section{Details of Baselines}
\label{sec:detail_baseline}

We provide additional details on the baseline models used in each benchmark. 
Because LIBERO, RLBench, and our real-world setup differ in task suites, action spaces, and available pretrained checkpoints, we follow the official or benchmark-compatible setup for each baseline whenever possible. All methods are evaluated under the same monocular test-time observation protocol within each benchmark, and no method receives additional camera views at test time.

\subsection{Multi-view Training Setting}

In Tab.~\ref{tab:libero_overall_avg} and Tab.~\ref{tab:rlbench_result_task_average}, ``Train Multi-view'' denotes baseline models trained with access to the same set of camera views used by VM-VLA. For each training sample, the RGB input is randomly selected with equal probability from the primary view and the available auxiliary views. This allows the baselines to observe demonstrations from the same multi-view images used by VM-VLA, while preserving a single-image input interface.

\subsection{LIBERO}
\noindent
\textbf{OpenVLA.}
For the single-view setting, we use the official OpenVLA LIBERO checkpoints and evaluation code. For the multi-view setting, we initialize from the OpenVLA-7B checkpoint pretrained on Open X-Embodiment~\cite{o2024open} and fine-tune it by uniformly sampling one of the available camera views as input. All other details follow the official OpenVLA implementation.

\noindent
\textbf{SpatialVLA.}
Because LIBERO fine-tuned SpatialVLA checkpoints are not publicly available, we initialize from the released SpatialVLA-4B-224-pt checkpoint and fine-tune it on LIBERO using the official codebase.

\noindent
\textbf{\boldmath$\pi_{0.5}$.}
We include $\pi_{0.5}$ as a recent large-scale VLA baseline with strong generalization ability. Although the released implementation supports multi-view image inputs, we adapt it to our monocular protocol by using only the selected single RGB view during fine-tuning and evaluation. All other training details follow the official recipe whenever applicable.

\subsection{RLBench}
\noindent
\textbf{OpenVLA.}
For RLBench, we initialize from the OpenVLA-7B checkpoint pretrained on Open X-Embodiment and fine-tune it on the RLBench training demonstrations, as no official OpenVLA checkpoint is available for our setting. For the multi-view setting, we uniformly sample one of the available camera views as input during training. All other details follow the official OpenVLA implementation whenever applicable.

\noindent
\textbf{CogAct.}
For RLBench, we initialize from CogAct-Base and fine-tune it on the RLBench training demonstrations. For the multi-view setting, we uniformly sample one of the available camera views as input. All other details follow the official CogAct implementation whenever applicable.

\noindent
\textbf{MoLeVLA.}
For RLBench, we use the MoLe-CogAct variant, which builds on the CogAct backbone. We initialize from the CogAct-Base checkpoint and fine-tune the model on the RLBench training demonstrations following the released MoLe-CogAct code. For the multi-view setting, we uniformly sample one of the available camera views as input. All other details follow the official MoLe-CogAct implementation whenever applicable.

\subsection{Real-world Experiments}
\noindent
\textbf{OpenVLA.}
We initialize from the OpenVLA-7B checkpoint pretrained on Open X-Embodiment and fine-tune it on our collected real-world demonstrations. The model is evaluated under the same monocular test-time camera views as VM-VLA.

\begin{figure*}[t]
\begin{center}
\includegraphics[width=.99\linewidth]{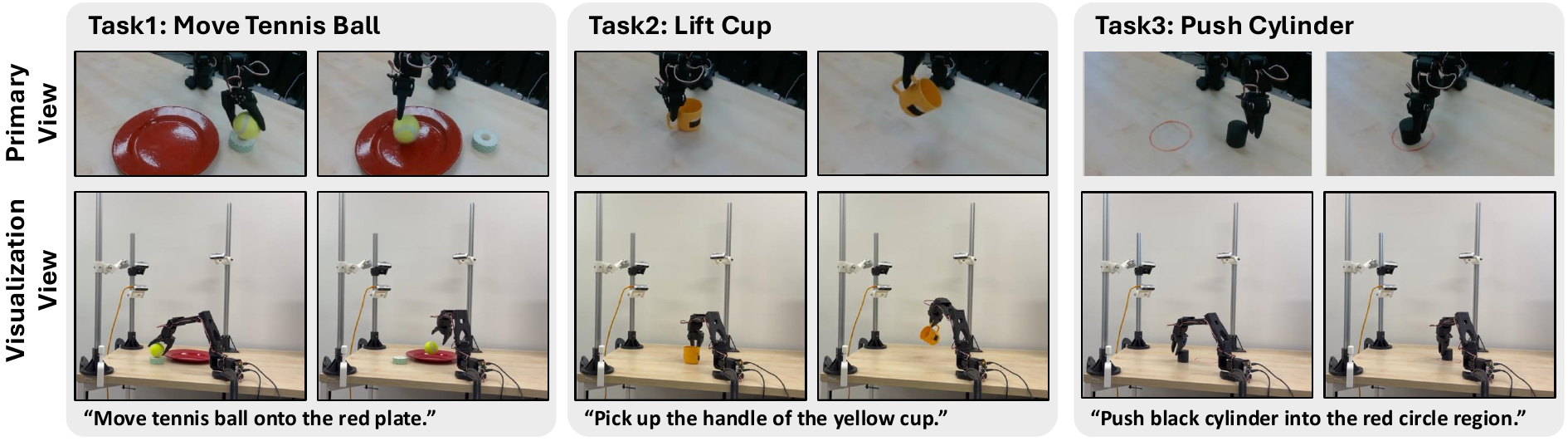}
\caption{\textbf{Real-world experiments.} We evaluate VM-VLA on three real-world manipulation tasks. For each task, we show the initial and goal states to illustrate the task objective. We also provide an additional image from a \textit{visualization view} to better show the scene and object arrangement; this view is used only for visualization and is not used during training or evaluation.
}
\label{fig:real_setup}
\end{center}
\end{figure*}

\noindent
\textbf{\boldmath$\pi_{0.5}$.}
We fine-tune the released $\pi_{0.5}$ base model on our collected real-world demonstrations. Since the released implementation supports multi-view image inputs, we adapt it to our monocular protocol by using only the selected single RGB view during fine-tuning and evaluation.

\section{Details of Real-world Experiments}
\label{sec:detail_real}

\subsection{Data Collection}
We collect real-world demonstrations using a teleoperation system composed of two SO-101 arms, where one arm serves as the leader arm and the other as the follower arm. During data collection, a human expert controls the leader arm, and the follower arm is controlled in joint space to track the leader arm's joint positions as target commands. We record action data as joint angles and proprioceptive data as the 6D end-effector pose and the gripper motor angle.

To obtain multi-view observations for training, we use three Intel RealSense D435i cameras mounted as third-view cameras. The cameras are fixed to observe the manipulation workspace from different viewpoints. Specifically, the three cameras are placed on an approximate hemisphere centered around the workspace, with roughly $90^\circ$ azimuth intervals between neighboring cameras. 
\rev{The camera poses used during training are calibrated with Kalibr~\cite{furgale2013unified} using an AprilTag grid target.}
The overall real-world setup is illustrated in Fig.~\ref{fig:real_setup}.
All RGB images are recorded at a resolution of $640 \times 360$. The image streams, action data, and proprioceptive states are synchronized at 30 Hz. For each task, we collect 100 demonstrations.

\subsection{Evaluation}
We evaluate the trained policies under both the original camera view and novel camera views. For the original-view setting, we use the front camera among the three cameras used during training. For novel-view evaluation, we use three camera poses that are not used during training: two views obtained by changing the azimuth angle by approximately $\pm45^\circ$ relative to the front camera, and one view obtained by changing the elevation angle relative to the front camera.

During evaluation, the policy receives only a single RGB observation and does not receive images from the other cameras. The policy also does not receive camera pose information. Therefore, the evaluation follows the monocular deployment setting and tests whether the policy can generalize to unseen camera viewpoints without explicit camera-pose conditioning.

For each task and each camera setting, we conduct 10 independent trials. A trial is counted as successful if the robot completes the goal specified by the task instruction within the rollout horizon. We report the success rate as the fraction of successful trials.

\begin{table*}[t]
\centering
\vspace{-20pt}
\begin{minipage}[t][0.36\textheight][c]{0.56\textwidth}
\centering
\small
\setlength{\tabcolsep}{5pt}
\begin{tabular}{lccc}
\toprule
Bin & PSNR (dB) $\uparrow$ & RMSE (m) $\downarrow$ & $\delta_{1.25}\uparrow$ \\
\midrule
1  & 16.08 & 0.263 & 0.826 \\
2  & 15.28 & 0.284 & 0.802 \\
3  & 15.26 & 0.279 & 0.798 \\
4  & 15.72 & 0.283 & 0.804 \\
5  & 15.40 & 0.288 & 0.788 \\
6  & 15.52 & 0.296 & 0.784 \\
7  & 15.69 & 0.304 & 0.777 \\
8  & 15.36 & 0.382 & 0.729 \\
9  & 15.35 & 0.370 & 0.742 \\
10 & 15.26 & 0.387 & 0.738 \\
\midrule
All & 15.48 & 0.312 & 0.780 \\
\bottomrule
\end{tabular}
\captionof{table}{\textbf{Novel-view reconstruction quality across viewpoint bins.}
Using four DA3 (Depth Anything 3) input views, we evaluate RGB and depth reconstruction against simulator ground truth. The augmented viewpoints are divided into 10 equal bins by their angular distance from the agent view, ranging from $10^\circ$ to $30^\circ$.}
\label{tab:novel_view_bins}
\end{minipage}
\hfill
\begin{minipage}[t][0.36\textheight][c]{0.40\textwidth}
\centering
\small
\setlength{\tabcolsep}{5pt}
\begin{tabular}{lccc}
\toprule
\# input views & PSNR $\uparrow$ & RMSE (m) $\downarrow$ & $\delta_{1.25}\uparrow$ \\
\midrule
2 & 14.55 & 0.252 & 0.683 \\
4 & 16.82 & 0.204 & 0.797 \\
6 & 17.78 & 0.182 & 0.862 \\
8 & 17.88 & 0.177 & 0.882 \\
\bottomrule
\end{tabular}
\captionof{table}{\textbf{Reconstruction quality versus the number of DA3 input views.}
Results are evaluated on LIBERO-Goal using a common set of valid pixels and
the depth range $[0.1,3.0]\,\mathrm{m}$.}
\label{tab:input_views}
\end{minipage}
\vspace{-10pt}
\end{table*}

\begin{figure*}[!p]
\centering
\begin{minipage}[c][0.96\textheight][c]{\textwidth}
\centering

\includegraphics[
    height=.60\textheight,
    keepaspectratio
]{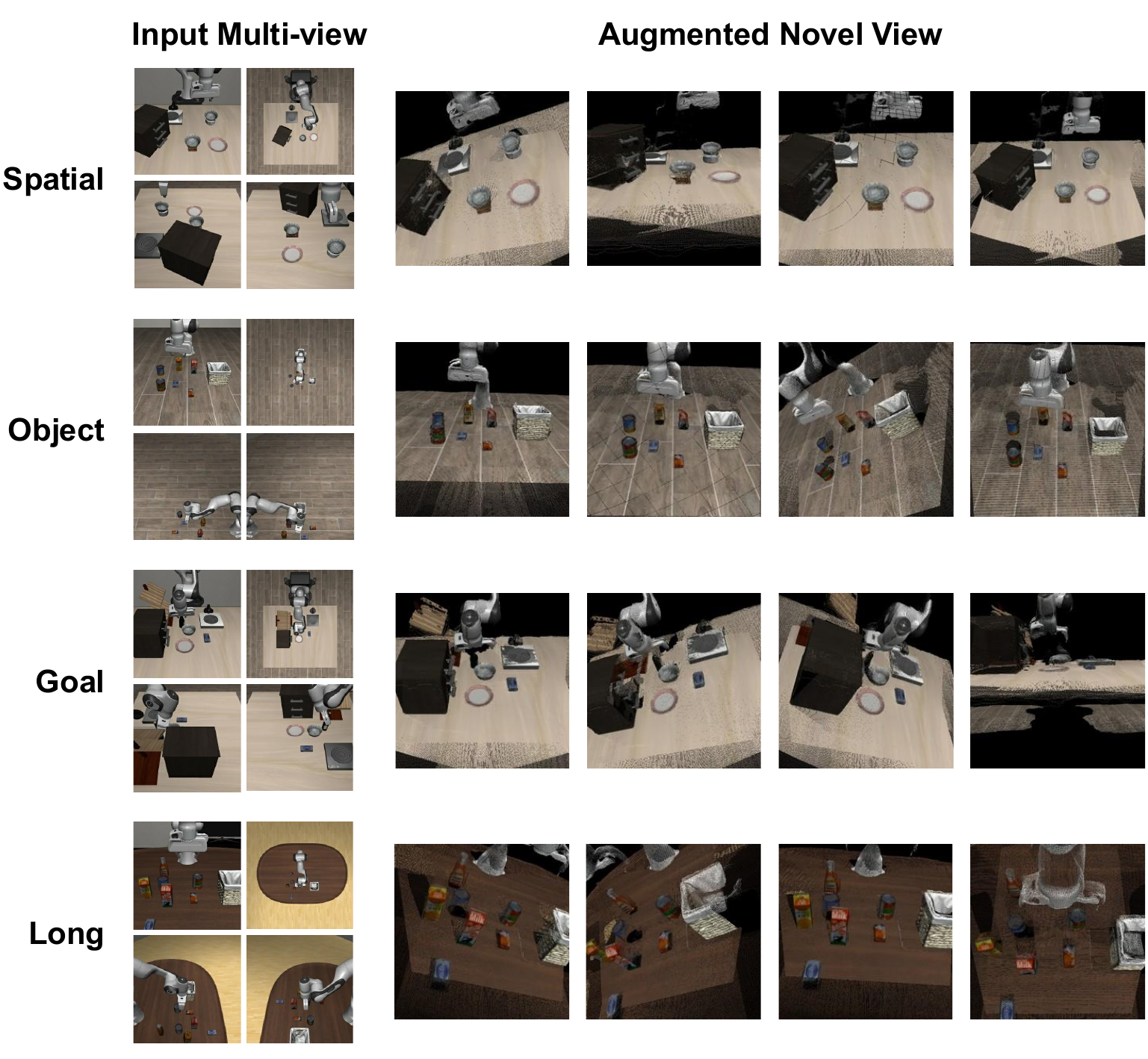}
\caption{\textbf{Viewpoint augmentation samples on LIBERO.}}
\label{fig:novel_viz_libero}

\vfill
\vspace{10pt}
\includegraphics[
    height=.30\textheight,
    keepaspectratio
]{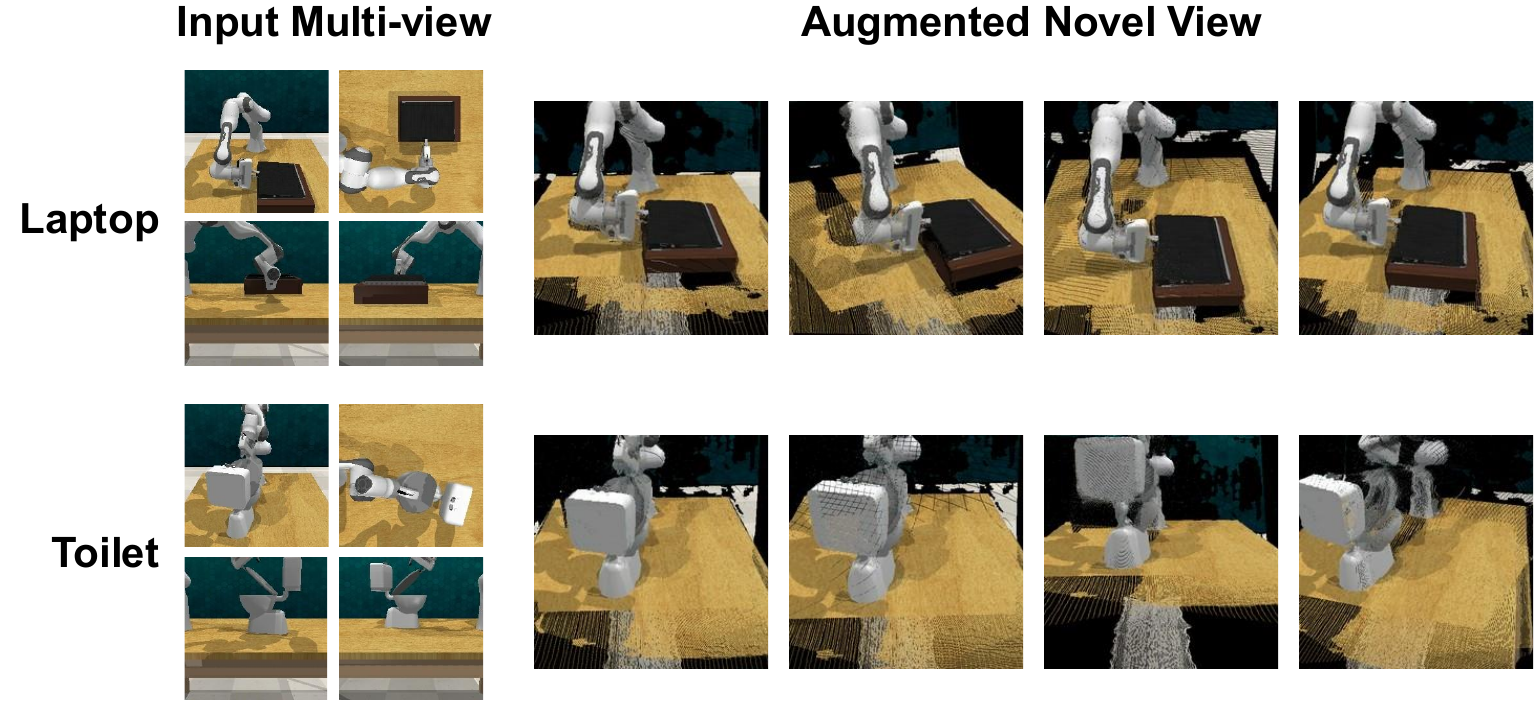}
\caption{\textbf{Viewpoint augmentation samples on RLBench.}}
\label{fig:novel_viz_rlbench}

\end{minipage}
\end{figure*}

\section{Additional Analysis}
\label{sec:additional_analysis}

\subsection{Novel-view Augmentation Quality}

Tab.~\ref{tab:input_views} and Tab.~\ref{tab:novel_view_bins} quantitatively evaluate the quality of the augmented novel views. Increasing the number of DA3 input views consistently improves both appearance and depth reconstruction, indicating that broader multi-view coverage yields more complete scene geometry. Across viewpoint bins ranging from $10^\circ$ to $30^\circ$, reconstruction quality remains relatively stable, although depth accuracy generally decreases for more distant viewpoints due to reduced geometric coverage.

Fig.~\ref{fig:novel_viz_libero} and Fig.~\ref{fig:novel_viz_rlbench} show qualitative examples of our viewpoint augmentation results. We reconstruct a 3D point cloud from multi-view observations using a 3D foundation model~\cite{depthanything3}, and then render images from randomly sampled viewpoints. Compared with other representations such as 3D Gaussians, point clouds may contain incomplete regions, but they preserve the reconstructed scene geometry without requiring additional appearance optimization. By training on these diverse rendered viewpoints, VM-VLA learns to handle viewpoint changes and improves robustness under novel camera poses.

\subsection{Cross-view Reconstruction Quality}
\begin{figure*}[t]
\begin{center}
\includegraphics[width=.80\linewidth]{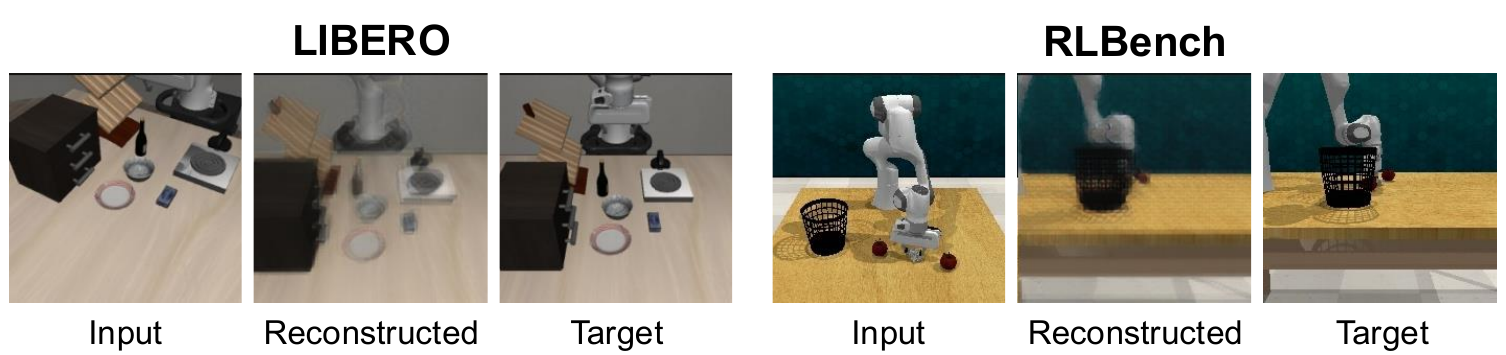}
\caption{\textbf{Cross-view reconstruction qualitative results.} Given an input image and a target relative pose, the model reconstructs the corresponding target-view image. Across both LIBERO and RLBench, it successfully generates views that differ substantially from the input, indicating an ability to capture the underlying 3D scene structure.
}
\label{fig:cross_view_quality}
\end{center}
\end{figure*}

Figure~\ref{fig:cross_view_quality} shows cross-view reconstruction results on LIBERO and RLBench. Given an input image and a relative pose query, the model reconstructs the scene from a substantially different novel viewpoint. The results show that VM-VLA can generate plausible novel-view reconstructions in LIBERO. In RLBench, despite the multi-task setup with ten tasks and varying object placements, VM-VLA still produces consistent reconstructions, suggesting that it learns a robust scene representation across viewpoints.

\begin{figure}[t]
\begin{center}
\includegraphics[width=.80\linewidth]{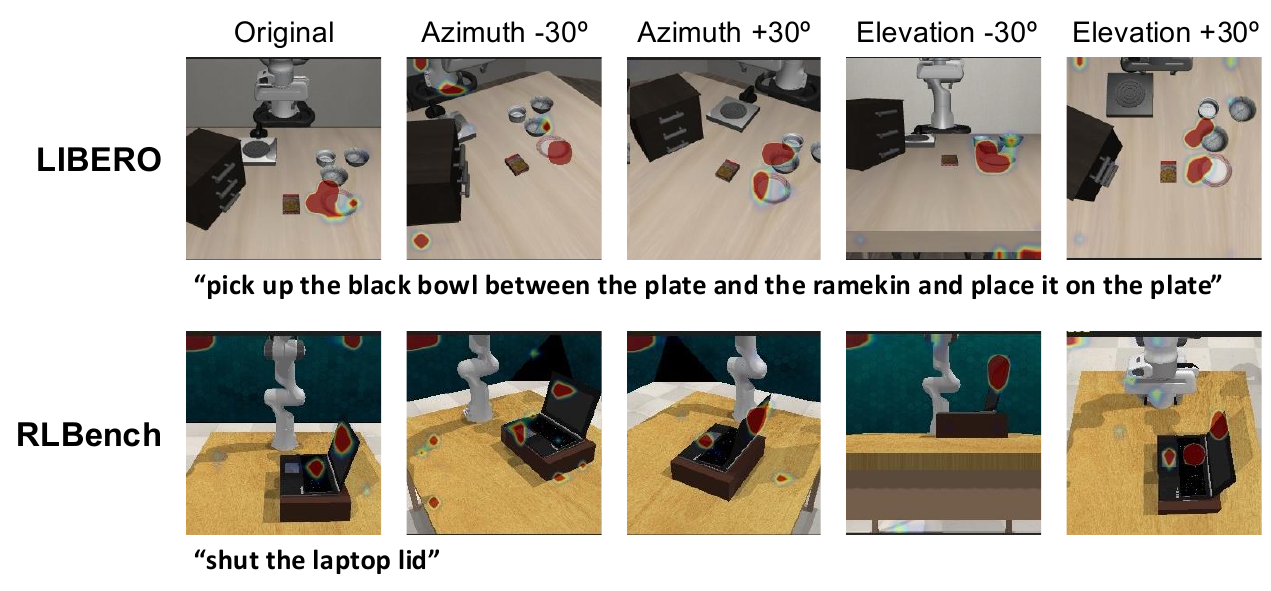}
\caption{\textbf{Vision-Language attention visualization in various viewpoints.} The model consistently attends to the target object indicated by the language instruction across diverse camera viewpoints.
}
\label{fig:vison_language_attention}
\end{center}
\end{figure}

\subsection{Visual-Language Attention Across Viewpoints}

We visualize the visual-language attention of our model under the original view and several novel views, as shown in Fig.~\ref{fig:vison_language_attention}. Across different viewpoints, the model consistently attends to task-relevant objects and regions referred to by the language instruction. These qualitative results suggest that our model maintains reasonable visual-language grounding even when the camera viewpoint changes.

\subsection{Multi-axis Viewpoint Perturbations}
We evaluated on LIBERO-Goal under novel viewpoints generated by jointly perturbing multiple camera parameters, including radius, azimuth, and elevation in Tab.~\ref{tab:sup_multiaxis}. Despite this more extreme setting, VM-VLA consistently outperforms the compared methods, demonstrating its robustness to compound viewpoint shifts.

\begin{table*}[t]
\centering
\begin{tabular}{l|c|c|ccc}
\toprule

\multirow{2}{*}{Method}
& \multirow{2}{*}{\thead{Train \\ Multi-view}}
& \multirow{2}{*}{\textbf{Orig.}}
& \multicolumn{3}{c}{
Novel View Parameters: Radius (m) / Azimuth (deg) / Elevation (deg)
} \\

\cmidrule(lr){4-6}

& & &
$-0.15$\,/\, $-15$\,/\, $-15$
& $0.30$\,/\, $-30$\,/\, $15$
& $0.30$\,/\, $30$\,/\, $30$ \\

\midrule

OpenVLA
& $\checkmark$
& 76.4
& 0.0
& 0.0
& 0.0 \\

$\pi_{0.5}$
& $\checkmark$
& 84.6
& 3.0
& 7.0
& 2.0 \\

\textbf{VM-VLA (Ours)}
& \textbf{$\checkmark$}
& \textbf{93.4}
& \textbf{90.0}
& \textbf{86.0}
& \textbf{83.0} \\

\bottomrule
\end{tabular}
\caption{\textbf{Performance under Simultaneous Multi-Axis Viewpoint Perturbations.}
Camera radius, azimuth, and elevation are jointly perturbed to evaluate robustness under compound camera pose changes that better reflect real-world deployment.}
\label{tab:sup_multiaxis}

\end{table*}

\subsection{LIBERO-Plus}
We evaluate VM-VLA on LIBERO-Plus~\cite{fei2025libero} to assess its generalization ability under diverse distribution shifts, including camera-position perturbations. As reported in Tab.~\ref{tab:libero_plus}, we follow the official LIBERO-Plus evaluation protocol and implementation, and obtain the results of the compared methods from the official leaderboard. VM-VLA achieves comparable or better performance across most perturbation categories, while showing particularly strong performance under camera perturbations. \rev{We additionally evaluate a combined setting in which a Camera and a Layout perturbation are applied simultaneously (Cam.+Layout), so that success requires visual grounding under a changed scene layout. VM-VLA retains 56.5\% success in this setting, whereas the baselines drop below 10\%.} These results demonstrate that our method improves viewpoint robustness without sacrificing generalization to other visual and environmental variations.

\begin{table*}[t]
\centering
\setlength{\tabcolsep}{5pt}
\renewcommand{\arraystretch}{1.08}

\resizebox{0.86\textwidth}{!}{
\begin{tabular}{l|cccccccc|c}
\toprule

\multirow{2}{*}{Method}
& \multicolumn{8}{c|}{LIBERO-Plus Success Rate (\%)}
& \rev{Combined} \\

\cmidrule(lr){2-9} \cmidrule(lr){10-10}

& Camera
& Robot
& Language
& Light
& Background
& Noise
& Layout
& Avg.
& \rev{Cam.+Layout} \\

\midrule

OpenVLA
& 0.8
& 3.5
& 23.0
& 8.1
& 34.8
& 15.2
& 28.5
& 15.6
& \rev{0.0} \\

$\pi_0$
& 13.8
& 6.0
& 58.8
& 85.0
& 81.4
& 79.0
& \textbf{68.9}
& 53.6
& \rev{9.6} \\

\midrule

\textbf{VM-VLA (Ours)}
& \textbf{79.2}
& \textbf{22.2}
& \textbf{59.4}
& \textbf{93.7}
& \textbf{87.8}
& \textbf{81.9}
& 60.5
& \textbf{67.5}
& \rev{\textbf{56.5}} \\

\bottomrule
\end{tabular}
}

\caption{\textbf{Comparison on the LIBERO-Plus Benchmark.}
We report the success rate under each perturbation category.
All methods are evaluated across the four task suites of the original LIBERO benchmark. Results of other methods are from the official leaderboard\rev{, except Cam.+Layout, where a Camera and a Layout perturbation are applied simultaneously and all methods are evaluated by us.}}
\vspace{-5pt}
\label{tab:libero_plus}
\end{table*}

\section{Task-wise Results}
\label{sec:taskwise}

\subsection{LIBERO \rev{Suite-wise} Performance and Ablation Study}
In the main paper, we averaged the performances from four suites, which are Spatial, Object, Goal and Long suites. 
In Tab.~\ref{tab:libero_taskwise_detail}, we report each performance of \rev{all four LIBERO suites} across diverse view settings. VM-VLA improves the overall performance in both original view and novel views. The gain stems from the explicit geometric supervision provided by our viewpoint augmentation and pose-aware conditioning.
Tab.~\ref{tab:full_ablation_libero} extends the ablation study in the main paper with per-suite results on LIBERO. Novel-view performance improves steadily as each component is added, indicating that all three contribute to viewpoint robustness.

\begin{table*}[!t]
\centering
\begin{tabular}{c|cccc|cccccccc|cc}
\toprule
\multirow{2}{*}{ID}
& \multirow{2}{*}{\thead{Train\\MV}}
& \multirow{2}{*}{\thead{View\\Aug.}}
& \multirow{2}{*}{\thead{CV\\Recon.}}
& \multirow{2}{*}{\thead{Pose\\Cond.}}
& \multicolumn{2}{c}{Spatial}
& \multicolumn{2}{c}{Object}
& \multicolumn{2}{c}{Goal}
& \multicolumn{2}{c|}{Long}
& \multicolumn{2}{c}{Avg.} \\
\cmidrule(lr){6-7}\cmidrule(lr){8-9}\cmidrule(lr){10-11}\cmidrule(lr){12-13}\cmidrule(lr){14-15}
& & & & & Orig. & Novel & Orig. & Novel & Orig. & Novel & Orig. & Novel & Orig. & Novel \\
\midrule
1 & $\times$     & $\times$     & $\times$     & $\times$     &  79.4 & 15.5 & 89.7 & 16.8 & 87.4 & 17.8 & 58.4 & 2.5 & 78.7 & 13.2 \\
2 & $\checkmark$  & $\times$     & $\times$     & $\times$     & 78.2 & 16.1 & 92.2 & 22.8 & 86.0 & 18.3 & 56.0 & 6.7 & 78.1 & 16.0 \\
3 & $\checkmark$ & $\checkmark$ & $\times$     & $\times$     & 72.0 & 63.3 & 91.4 & 68.9 & 84.8 & 66.1 & 52.0 & 8.3 & 75.1 & 51.7 \\
4 & $\checkmark$    & $\checkmark$ & $\checkmark$ & $\times$     & 79.4 & 78.6 & 96.4 & 90.1 & 91.8 & 81.8 & 58.8 & 34.3 & 81.6 & 71.2 \\
\rowcolor{gray!15}
5 & $\checkmark$ & $\checkmark$ & $\checkmark$ & $\checkmark$ & \textbf{85.8} & \textbf{83.3} & \textbf{97.8} & \textbf{96.0} & \textbf{93.4} & \textbf{88.6} & \textbf{61.2} & \textbf{41.1} & \textbf{84.6} & \textbf{77.3} \\
\bottomrule
\end{tabular}
\caption{\textbf{Full results of the ablation study on LIBERO.}}
\label{tab:full_ablation_libero}
\end{table*}

\subsection{RLBench Task-wise Performance}
In the main paper, we report task-averaged performance for each view setting in RLBench. In Tab.~\ref{tab:rlbench_result_detail}, we provide the full task-wise results across all ten RLBench tasks and all evaluated view settings. Although VM-VLA improves novel-view robustness, some tasks remain challenging, especially those requiring delicate control or precise spatial alignment, such as \textit{Sweep to Dustpan} and \textit{Frame off Hanger}. This suggests that VM-VLA improves geometric understanding and viewpoint robustness, but still inherits limitations from the limited spatial information available in a single RGB view. Improving fine-grained manipulation under monocular observation remains an important direction for future work.

\subsection{Task-wise Performance of Real-world Deployment}
We provide the full task-wise results across all three real-world tasks in Tab.~\ref{tab:sup_real_world}. VM-VLA exhibits a smaller performance drop under viewpoint perturbations than the baselines, indicating that it enables viewpoint-robust manipulation in practical deployment settings.

\begin{table*}[!p]
\centering
\setlength{\tabcolsep}{1mm}
{\small
\begin{tabular}{cl|c|cc|cccc|cccc|cccc}
\toprule
\multirow{3}{*}{Task} & \multirow{3}{*}{Method} & \multirow{3}{*}{\thead{Train \\ MV}} & \multirow{3}{*}{\textbf{Orig.}} & \multirow{3}{*}{\textbf{\thead{Nov. \\ Avg.}}} & \multicolumn{12}{c}{Novel View Parameters} \\
\cmidrule{6-17}
& & & & & \multicolumn{4}{c|}{Radius (m)} & \multicolumn{4}{c|}{Azimuth (deg)} & \multicolumn{4}{c}{Elevation (deg)} \\
\cmidrule{6-17}
& & & & & -0.3 & -0.15 & 0.15 & 0.3 & -30 & -15 & 15 & 30 & -30 & -15 & 15 & 30 \\
\midrule
& OpenVLA~\shortcite{kim2024openvla} & $\times$ & 84.7\rev{$^{*}$} & 1.7 & 0.0 & 0.0 & 1.0 & 0.0 & 1.0 & 0.0 & 7.0 & 1.0 & 0.0 & 0.0 & 10.0 & 0.0 \\
& SpatialVLA~\shortcite{qu2025spatialvla} & $\times$ & \textbf{88.2}\rev{$^{*}$} & 4.4 & 0.0 & 2.0 & 23.0 & 0.0 & 1.0 & 4.0 & 4.0 & 0.0 & 0.0 & 3.0 & 15.0 & 1.0 \\
& ${\pi_{0.5}}^\dagger$~\shortcite{intelligence2025pi05} & $\times$ & 86.6 & 22.3 & 2.0 & 8.0 & 32.0 & 0.0 & 23.0 & 56.0 & 52.0 & 19.0 & 0.0 & 18.0 & 52.0 & 6.0 \\
\cmidrule{2-17}
\rowcolor{gray!15} \cellcolor{white} & OpenVLA~\shortcite{kim2024openvla} & $\checkmark$ & 77.6 & 7.1 & 0.0 & 0.0 & 20.0 & 0.0 & 5.0 & 10.0 & 20.0 & 20.0 & 0.0 & 0.0 & 10.0 & 0.0 \\
\rowcolor{gray!15} \cellcolor{white} & SpatialVLA~\shortcite{qu2025spatialvla} & $\checkmark$ & 73.2 & 9.0 & 0.0 & 1.0 & 35.0 & 0.0 & 19.0 & 27.0 & 5.0 & 5.0 & 0.0 & 3.0 & 13.0 & 0.0 \\
\rowcolor{gray!15} \cellcolor{white} & ${\pi_{0.5}}^\dagger$~\shortcite{intelligence2025pi05} & $\checkmark$ & 81.0 & 26.0 & 0.0 & 18.0 & 24.0 & 0.0 & 52.0 & 42.0 & 64.0 & 30.0 & 4.0 & 14.0 & 56.0 & 8.0 \\
\rowcolor{gray!15} \cellcolor{white} \multirow{-7}{*}{Spatial} & \textbf{VM-VLA (Ours)} & \textbf{\checkmark} & 85.8 & \textbf{83.3} & \textbf{84.0} & \textbf{87.0} & \textbf{81.0} & \textbf{80.0} & \textbf{89.0} & \textbf{78.0} & \textbf{84.0} & \textbf{80.0} & \textbf{86.0} & \textbf{84.0} & \textbf{84.0} & \textbf{83.0} \\
\midrule

& OpenVLA~\shortcite{kim2024openvla} & $\times$ & 88.4\rev{$^{*}$} & 1.7 & 0.0 & 0.0 & 16.0 & 4.0 & 0.0 & 0.0 & 0.0 & 0.0 & 0.0 & 0.0 & 0.0 & 0.0 \\
& SpatialVLA~\shortcite{qu2025spatialvla} & $\times$ & 89.9\rev{$^{*}$} & 0.7 & 0.0 & 0.0 & 7.0 & 1.0 & 0.0 & 0.0 & 0.0 & 0.0 & 0.0 & 0.0 & 0.0 & 0.0 \\
& ${\pi_{0.5}}^\dagger$~\shortcite{intelligence2025pi05} & $\times$ & 73.8 & 21.8 & 1.0 & 43.0 & 59.0 & 24.0 & 32.0 & 54.0 & 17.0 & 8.0 & 1.0 & 12.0 & 11.0 & 0.0 \\
\cmidrule{2-17}
\rowcolor{gray!15} \cellcolor{white} & OpenVLA~\shortcite{kim2024openvla} & $\checkmark$ & 82.8 & 1.8 & 0.0 & 0.0 & 20.0 & 2.0 & 0.0 & 0.0 & 0.0 & 0.0 & 0.0 & 0.0 & 0.0 & 0.0 \\
\rowcolor{gray!15} \cellcolor{white} & SpatialVLA~\shortcite{qu2025spatialvla} & $\checkmark$ & 78.6 & 1.8 & 0.0 & 0.0 & 19.0 & 1.0 & 1.0 & 0.0 & 0.0 & 0.0 & 0.0 & 0.0 & 1.0 & 0.0 \\
\rowcolor{gray!15} \cellcolor{white} & ${\pi_{0.5}}^\dagger$~\shortcite{intelligence2025pi05} & $\checkmark$ & 85.4 & 
21.3 &	2.0& 	50.0&	58.0&	26.0&	18.0&	50.0&	18.0&	10.0&	4.0&	12.0&	8.0&	0.0 \\
\rowcolor{gray!15} \cellcolor{white} \multirow{-7}{*}{Object} & \textbf{VM-VLA (Ours)} & \textbf{$\checkmark$} & \textbf{97.8} & \textbf{96.0} & \textbf{98.0} & \textbf{98.0} & \textbf{98.0} & \textbf{97.0} & \textbf{93.0} & \textbf{96.0} & \textbf{95.0} & \textbf{96.0} & \textbf{94.0} & \textbf{96.0} & \textbf{96.0} & \textbf{95.0} \\
\midrule

& OpenVLA~\shortcite{kim2024openvla} & $\times$ & 79.2\rev{$^{*}$} & 1.8 & 0.0 & 0.0 & 5.0 & 0.0 & 0.0 & 3.0 & 0.0 & 3.0 & 0.0 & 0.0 & 10.0 & 0.0 \\
& SpatialVLA~\shortcite{qu2025spatialvla} & $\times$ & 78.6\rev{$^{*}$} & 8.6 & 0.0 & 0.0 & 48.0 & 13.0 & 2.0 & 3.0 & 4.0 & 10.0 & 4.0 & 8.0 & 8.0 & 3.0 \\
& ${\pi_{0.5}}^\dagger$~\shortcite{intelligence2025pi05} & $\times$ & 88.6 & 21.3 & 2.0 & 12.0 & 39.0 & 33.0 & 11.0 & 50.0 & 41.0 & 16.0 & 7.0 & 20.0 & 22.0 & 3.0 \\
\cmidrule{2-17}
\rowcolor{gray!15} \cellcolor{white} & OpenVLA~\shortcite{kim2024openvla} & $\checkmark$ & 76.4 & 8.7 & 0.0 & 0.0 & 42.0 & 20.0 & 4.0 & 8.0 & 6.0 & 8.0 & 4.0 & 2.0 & 6.0 & 4.0 \\
\rowcolor{gray!15} \cellcolor{white} & SpatialVLA~\shortcite{qu2025spatialvla} & $\checkmark$ & 77.6 & 9.1 & 1.0 & 0.0 & 57.0 & 13.0 & 3.0 & 4.0 & 3.0 & 2.0 & 4.0 & 10.0 & 9.0 & 3.0 \\
\rowcolor{gray!15} \cellcolor{white} & ${\pi_{0.5}}^\dagger$~\shortcite{intelligence2025pi05} & $\checkmark$ & 84.6 & 22.3 & 5.0 & 8.0 & 47.0 & 19.0 & 20.0 & 35.0 & 36.0 & 24.0 & 8.0 & 29.0 & 23.0 & 14.0 \\
\rowcolor{gray!15} \cellcolor{white} \multirow{-7}{*}{Goal} & \textbf{VM-VLA (Ours)} & \textbf{$\checkmark$} & \textbf{93.4} & \textbf{88.6} & \textbf{90.0} & \textbf{91.0} & \textbf{92.0} & \textbf{89.0} & \textbf{91.0} & \textbf{87.0} & \textbf{87.0} & \textbf{83.0} & \textbf{83.0} & \textbf{84.0} & \textbf{93.0} & \textbf{93.0} \\
\midrule

& OpenVLA~\shortcite{kim2024openvla} & $\times$ & 53.7\rev{$^{*}$} & 0.0 & 0.0 & 0.0 & 0.0 & 0.0 & 0.0 & 0.0 & 0.0 & 0.0 & 0.0 & 0.0 & 0.0 & 0.0 \\
& SpatialVLA~\shortcite{qu2025spatialvla} & $\times$ & 55.5\rev{$^{*}$} & 0.0 & 0.0 & 0.0 & 0.0 & 0.0 & 0.0 & 0.0 & 0.0 & 0.0 & 0.0 & 0.0 & 0.0 & 0.0 \\
& ${\pi_{0.5}}^\dagger$~\shortcite{intelligence2025pi05} & $\times$ & 50.6 & 4.2 & 0.0 & 0.0 & 25.0 & 0.0 & 2.0 & 7.0 & 4.0 & 3.0 & 0.0 & 2.0 & 6.0 & 1.0 \\
\cmidrule{2-17}
\rowcolor{gray!15} \cellcolor{white} & OpenVLA~\shortcite{kim2024openvla} & $\checkmark$ & 42.2 & 0.5 & 0.0 & 0.0 & 6.0 & 0.0 & 0.0 & 0.0 & 0.0 & 0.0 & 0.0 & 0.0 & 0.0 & 0.0 \\
\rowcolor{gray!15} \cellcolor{white} & SpatialVLA~\shortcite{qu2025spatialvla} & $\checkmark$ & 46.2 & 0.2 & 0.0 & 0.0 & 2.0 & 0.0 & 0.0 & 0.0 & 0.0 & 0.0 & 0.0 & 0.0 & 0.0 & 0.0 \\
\rowcolor{gray!15} \cellcolor{white} & ${\pi_{0.5}}^\dagger$~\shortcite{intelligence2025pi05} & $\checkmark$ & 55.2 & 4.1 & 0.0 & 0.0 & 21.0 & 1.0 & 2.0 & 8.0 & 6.0 & 8.0 & 0.0 & 1.0 & 2.0 & 0.0 \\
\rowcolor{gray!15} \cellcolor{white} \multirow{-7}{*}{Long} & \textbf{VM-VLA (Ours)} & \textbf{$\checkmark$} & \textbf{61.2} & \textbf{41.1} & \textbf{23.0} & \textbf{39.0} & \textbf{58.0} & \textbf{46.0} & \textbf{32.0} & \textbf{48.0} & \textbf{49.0} & \textbf{40.0} & \textbf{30.0} & \textbf{46.0} & \textbf{52.0} & \textbf{30.0} \\
\midrule\midrule

& OpenVLA~\shortcite{kim2024openvla} & $\times$ & 76.5\rev{$^{*}$} & 1.3 & 0.0 & 0.0 & 5.5 & 1.0 & 0.2 & 0.8 & 1.8 & 1.0 & 0.0 & 0.0 & 5.0 & 0.0 \\
& SpatialVLA~\shortcite{qu2025spatialvla} & $\times$ & 78.1\rev{$^{*}$} & 3.4 & 0.0 & 0.5 & 19.5 & 3.5 & 0.8 & 1.8 & 2.0 & 2.5 & 1.0 & 2.8 & 5.8 & 1.0 \\
& ${\pi_{0.5}}^\dagger$~\shortcite{intelligence2025pi05} & $\times$ & 74.9 & 17.4 & 1.2 & 15.8 & 38.8 & 14.2 & 17.0 & 41.8 & 28.5 & 11.5 & 2.0 & 13.0 & 22.8 & 2.5 \\
\cmidrule{2-17}
\rowcolor{gray!15} \cellcolor{white} & OpenVLA~\shortcite{kim2024openvla} & $\checkmark$ & 69.8 & 4.5 & 0.0 & 0.0 & 22.0 & 5.5 & 2.2 & 4.5 & 6.5 & 7.0 & 1.0 & 0.5 & 4.0 & 1.0 \\
\rowcolor{gray!15} \cellcolor{white} & SpatialVLA~\shortcite{qu2025spatialvla} & $\checkmark$ & 68.9 & 5.0 & 0.2 & 0.2 & 28.2 & 3.5 & 5.8 & 7.8 & 2.0 & 1.8 & 1.0 & 3.2 & 5.8 & 0.8 \\
\rowcolor{gray!15} \cellcolor{white} & ${\pi_{0.5}}^\dagger$~\shortcite{intelligence2025pi05} & $\checkmark$ & 76.6 & 18.4 & 1.8 & 19.0 & 37.5 & 11.5 & 23.0 & 33.8 & 31.0 & 18.0 & 4.0 & 14.0 & 22.3 & 5.5 \\
\rowcolor{gray!15} \cellcolor{white} \multirow{-7}{*}{\textbf{Overall Avg.}} & \textbf{VM-VLA (Ours)} & \textbf{$\checkmark$} &  \textbf{84.6} & \textbf{77.3} & \textbf{73.8} & \textbf{78.8} & \textbf{82.3} & \textbf{78.0} & \textbf{76.3} & \textbf{77.3} & \textbf{78.8} & \textbf{74.8} & \textbf{73.3} & \textbf{77.5} & \textbf{81.3} & \textbf{75.3} \\
\bottomrule
\end{tabular}
}
\caption{\textbf{\rev{Suite-wise} Performance on LIBERO.} ``Train MV'' indicates whether multi-view data is used during training. ``Orig.'' and ``Nov. Avg.'' represent success rates on original view and the average across all novel view parameters, respectively. $\dagger$ denotes models fine-tuned from a released \rev{multi-camera} configuration under our single-image protocol. \rev{$^{*}$: reported in the original papers.}}
\label{tab:libero_taskwise_detail}
\end{table*}

\begin{table*}[h]
\centering
\setlength{\tabcolsep}{1.0pt}
\small
\begin{tabular}{c|l|c|ccccccccccc}
\toprule
\textbf{View} & \textbf{Methods} & \textbf{\thead{Train \\ MV}} 
& \makecell{\textbf{Rubbish}\\\textbf{Bin}}
& \makecell{\textbf{Close}\\\textbf{Box}}
& \makecell{\textbf{Laptop}\\\textbf{Lid}}
& \makecell{\textbf{Umbrella}\\\textbf{Stand}}
& \makecell{\textbf{Close}\\\textbf{Fridge}}
& \makecell{\textbf{Sweep}\\\textbf{Dustpan}}
& \makecell{\textbf{Phone}\\\textbf{Base}}
& \makecell{\textbf{Change}\\\textbf{Clock}}
& \makecell{\textbf{Toilet}\\\textbf{Seat}}
& \makecell{\textbf{Frame}\\\textbf{Hanger}}
& \textbf{Avg.} \\
\hline

& OpenVLA~\shortcite{kim2024openvla}\rev{$^{*}$}
& $\times$
& 8.0 & 72.0 & 64.0 & 28.0 & \textbf{88.0} & 68.0 & 20.0 & 16.0 & 76.0 & 12.0 & 45.4 \\
& CogAct~\shortcite{li2024cogact}\rev{$^{*}$}
& $\times$
& \textbf{60.0} & 64.0 & 76.0 & 32.0 & 48.0 & 44.0 & 56.0 & 12.0 & \textbf{100.0} & 60.0 & 57.2 \\
& MoLeVLA~\shortcite{zhang2026mole}\rev{$^{*}$}
& $\times$
& 24.0 & 84.0 & 80.0 & 36.0 & \textbf{88.0} & 68.0 & 36.0 & 20.0 & \textbf{100.0} & \textbf{72.0} & 60.8 \\

\rowcolor{gray!15}\cellcolor{white}
& OpenVLA~\shortcite{kim2024openvla}
& $\checkmark$
& 28.0 & 60.0 & 60.0 & 32.0 & 64.0 & 88.0 & 32.0 & 0.0 & 68.0 & 12.0 & 44.4 \\
\rowcolor{gray!15}\cellcolor{white}
& CogAct~\shortcite{li2024cogact}
& $\checkmark$
& 20.0 & 64.0 & 80.0 & 56.0 & 48.0 & 96.0 & 52.0 & 32.0 & 52.0 & 44.0 & 54.4\\
\rowcolor{gray!15}\cellcolor{white}
& MoLeVLA~\shortcite{zhang2026mole}
& $\checkmark$
& 16.0 & 68.0 & 72.0 & \textbf{68.0} & 64.0 & \textbf{100.0} & 8.0 & \textbf{40.0} & 76.0 & 68.0 & 58.0\\
\rowcolor{gray!15}
\multirow{-7}{*}{\cellcolor{white}\textbf{Original}}
& \textbf{VM-VLA (Ours)}
& \textbf{$\checkmark$}
& 52.0 & \textbf{92.0} & \textbf{92.0} & 32.0 & 80.0 & 92.0 & \textbf{60.0} & 20.0 & 76.0 & 28.0 & \textbf{62.4} \\
\hline

& OpenVLA~\shortcite{kim2024openvla}
& $\times$
& 0.0 & 0.0 & 40.0 & 0.0 & 0.0 & 0.0 & 20.0 & 0.0 & \textbf{60.0} & 20.0 & 14.0 \\
& CogAct~\shortcite{li2024cogact}
& $\times$
& 0.0 & 0.0 & 40.0 & 0.0 & \textbf{80.0} & 0.0 & 0.0 & 0.0 & 0.0 & 0.0 & 12.0 \\
& MoLeVLA~\shortcite{zhang2026mole}
& $\times$
& 0.0 & 20.0 & 40.0 & 20.0 & 20.0 & 0.0 & 0.0 & 0.0 & 0.0 & 0.0 & 10.0 \\
\rowcolor{gray!15}\cellcolor{white}
& OpenVLA~\shortcite{kim2024openvla}
& $\checkmark$
& 0.0 & \textbf{100.0} & 40.0 & 0.0 & 20.0 & 20.0 & 0.0 & 0.0 & 20.0 & 0.0 & 20.0 \\
\rowcolor{gray!15}\cellcolor{white}
& CogAct~\shortcite{li2024cogact}
& $\checkmark$
& 0.0 & 40.0 & 40.0 & 20.0 & \textbf{80.0} & \textbf{60.0} & \textbf{40.0} & 0.0 & 40.0 & 0.0 & 32.0 \\
\rowcolor{gray!15}\cellcolor{white}
& MoLeVLA~\shortcite{zhang2026mole}
& $\checkmark$
& \textbf{60.0} & 80.0 & \textbf{60.0} & \textbf{40.0} & 40.0 & 40.0 & 20.0 & 0.0 & 0.0 & 0.0 & 34.0 \\
\rowcolor{gray!15}
\multirow{-7}{*}{\cellcolor{white}\makecell{\textbf{Radius} \\ \textbf{$-0.15$}}}
& \textbf{VM-VLA (Ours)}
& \textbf{$\checkmark$}
& \textbf{60.0} & \textbf{100.0} & \textbf{60.0} & 20.0 & 60.0 & \textbf{60.0} & 20.0 & 0.0 & \textbf{60.0} & \textbf{40.0} & \textbf{48.0} \\
\hline

& OpenVLA~\shortcite{kim2024openvla}
& $\times$
& 0.0 & \textbf{60.0} & 80.0 & \textbf{40.0} & 60.0 & 0.0 & \textbf{40.0} & 0.0 & 0.0 & 0.0 & 28.0 \\
& CogAct~\shortcite{li2024cogact}
& $\times$
& 0.0 & 0.0 & 40.0 & 0.0 & \textbf{100.0} & 0.0 & 0.0 & 20.0 & 0.0 & {20.0} & 18.0 \\
& MoLeVLA~\shortcite{zhang2026mole}
& $\times$
& 0.0 & 40.0 & 20.0 & 0.0 & 0.0 & 0.0 & 0.0 & 0.0 & 0.0 & 0.0 & 6.0 \\
\rowcolor{gray!15}\cellcolor{white}
& OpenVLA~\shortcite{kim2024openvla}
& $\checkmark$
& 0.0 & \textbf{60.0} & 20.0 & 0.0 & 40.0 & 0.0 & 20.0 & 0.0 & \textbf{60.0} & \textbf{40.0} & 24.0 \\
\rowcolor{gray!15}\cellcolor{white}
& CogAct~\shortcite{li2024cogact}
& $\checkmark$
& 0.0 & \textbf{60.0} & 40.0 & 20.0 & \textbf{100.0} & 20.0 & 0.0 & 0.0 & 0.0 & 0.0 & 24.0 \\
\rowcolor{gray!15}\cellcolor{white}
& MoLeVLA~\shortcite{zhang2026mole}
& $\checkmark$
& \textbf{60.0} & 40.0 & \textbf{100.0} & 20.0 & 0.0 & 0.0 & \textbf{40.0} & 20.0 & 40.0 & 0.0 & 32.0 \\
\rowcolor{gray!15}
\multirow{-7}{*}{\cellcolor{white}\makecell{\textbf{Radius} \\ \textbf{$+0.15$}}}
& \textbf{VM-VLA (Ours)}
& \textbf{$\checkmark$}
& 40.0 & 40.0 & 60.0 & \textbf{40.0} & \textbf{100.0} & \textbf{60.0} & \textbf{40.0} & \textbf{40.0} & 20.0 & 0.0 & \textbf{44.0} \\
\hline

& OpenVLA~\shortcite{kim2024openvla}
& $\times$
& \textbf{20.0} & 0.0 & 20.0 & 0.0 & 40.0 & 0.0 & 0.0 & 0.0 & 0.0 & 0.0 & 8.0 \\
& CogAct~\shortcite{li2024cogact}
& $\times$
& 0.0 & 0.0 & \textbf{80.0} & 0.0 & 20.0 & 0.0 & 20.0 & 0.0 & \textbf{40.0} & 0.0 & 16.0 \\
& MoLeVLA~\shortcite{zhang2026mole}
& $\times$
& 0.0 & 20.0 & \textbf{80.0} & 0.0 & \textbf{80.0} & 0.0 & 0.0 & 20.0 & 0.0 & 0.0 & 20.0 \\
\rowcolor{gray!15}\cellcolor{white}
& OpenVLA~\shortcite{kim2024openvla}
& $\checkmark$
& 0.0 & 0.0 & 40.0 & 0.0 & 40.0 & 0.0 & 0.0 & 0.0 & 20.0 & 0.0 & 10.0 \\
\rowcolor{gray!15}\cellcolor{white}
& CogAct~\shortcite{li2024cogact}
& $\checkmark$
& 0.0 & 20.0 & 0.0 & 0.0 & 40.0 & 0.0 & \textbf{40.0} & \textbf{40.0} & 0.0 & 0.0 & 14.0 \\
\rowcolor{gray!15}\cellcolor{white}
& MoLeVLA~\shortcite{zhang2026mole}
& $\checkmark$
& 0.0 & 20.0 & 0.0 & 0.0 & 40.0 & \textbf{20.0} & \textbf{40.0} & 0.0 & 0.0 & \textbf{20.0} & 14.0 \\
\rowcolor{gray!15}
\multirow{-7}{*}{\cellcolor{white}\makecell{\textbf{Azimuth} \\ \textbf{$-15$}}}
& \textbf{VM-VLA (Ours)}
& \textbf{$\checkmark$}
& \textbf{20.0} & \textbf{80.0} & \textbf{80.0} & \textbf{20.0} & \textbf{80.0} & \textbf{20.0} & \textbf{40.0} & 20.0 & 20.0 & 0.0 & \textbf{38.0} \\
\hline

& OpenVLA~\shortcite{kim2024openvla}
& $\times$
& 0.0 & 40.0 & 40.0 & 20.0 & 0.0 & 0.0 & 0.0 & 0.0 & 0.0 & 0.0 & 10.0 \\
& CogAct~\shortcite{li2024cogact}
& $\times$
& 0.0 & 0.0 & 0.0 & 0.0 & 40.0 & 0.0 & \textbf{20.0} & \textbf{20.0} & 20.0 & 0.0 & 10.0 \\
& MoLeVLA~\shortcite{zhang2026mole}
& $\times$
& 0.0 & 40.0 & 20.0 & 20.0 & 60.0 & 0.0 & 0.0 & 0.0 & 0.0 & 0.0 & 14.0 \\
\rowcolor{gray!15}\cellcolor{white}
& OpenVLA~\shortcite{kim2024openvla}
& $\checkmark$
& \textbf{20.0} & 40.0 & 20.0 & \textbf{40.0} & 20.0 & 0.0 & 0.0 & 0.0 & \textbf{80.0} & \textbf{40.0} & 26.0 \\
\rowcolor{gray!15}\cellcolor{white}
& CogAct~\shortcite{li2024cogact}
& $\checkmark$
& 0.0 & 40.0 & 0.0 & 0.0 & 40.0 & 20.0 & \textbf{20.0} & \textbf{20.0} & 0.0 & 20.0 & 16.0 \\
\rowcolor{gray!15}\cellcolor{white}
& MoLeVLA~\shortcite{zhang2026mole}
& $\checkmark$
& \textbf{20.0} & 40.0 & 0.0 & 20.0 & 0.0 & 20.0 & \textbf{20.0} & \textbf{20.0} & 20.0 & 0.0 & 16.0 \\
\rowcolor{gray!15}
\multirow{-7}{*}{\cellcolor{white}\makecell{\textbf{Azimuth} \\ \textbf{$+15$}}}
& \textbf{VM-VLA (Ours)}
& \textbf{$\checkmark$}
& \textbf{20.0} & \textbf{100.0} & \textbf{80.0} & \textbf{40.0} & \textbf{80.0} & \textbf{60.0} & \textbf{20.0} & 0.0 & 60.0 & 20.0 & \textbf{48.0} \\
\hline

& OpenVLA~\shortcite{kim2024openvla}
& $\times$
& 0.0 & 0.0 & \textbf{40.0} & 0.0 & \textbf{60.0} & 0.0 & 0.0 & 0.0 & 20.0 & \textbf{20.0} & 14.0 \\
& CogAct~\shortcite{li2024cogact}
& $\times$
& 0.0 & 0.0 & 20.0 & 0.0 & 0.0 & 0.0 & 0.0 & 0.0 & 0.0 & 0.0 & 2.0 \\
& MoLeVLA~\shortcite{zhang2026mole}
& $\times$
& \textbf{20.0} & 20.0 & 20.0 & 0.0 & 20.0 & 0.0 & 0.0 & 0.0 & 0.0 & 0.0 & 8.0 \\
\rowcolor{gray!15}\cellcolor{white}
& OpenVLA~\shortcite{kim2024openvla}
& $\checkmark$
& 0.0 & 0.0 & 0.0 & \textbf{40.0} & 40.0 & 0.0 & 0.0 & 0.0 & \textbf{60.0} & 0.0 & 14.0 \\
\rowcolor{gray!15}\cellcolor{white}
& CogAct~\shortcite{li2024cogact}
& $\checkmark$
& 0.0 & 20.0 & 0.0 & 0.0 & 20.0 & 0.0 & 0.0 & 0.0 & 0.0 & 0.0 & 4.0 \\
\rowcolor{gray!15}\cellcolor{white}
& MoLeVLA~\shortcite{zhang2026mole}
& $\checkmark$
& \textbf{20.0} & 0.0 & 20.0 & 0.0 & 20.0 & 0.0 & 0.0 & 0.0 & 0.0 & 0.0 & 6.0 \\
\rowcolor{gray!15}
\multirow{-7}{*}{\cellcolor{white}\makecell{\textbf{Elevation} \\ \textbf{$-15$}}}
& \textbf{VM-VLA (Ours)}
& \textbf{$\checkmark$}
& \textbf{20.0} & \textbf{40.0} & \textbf{40.0} & 20.0 & 20.0 & 0.0 & \textbf{40.0} & 0.0 & 40.0 & 0.0 & \textbf{22.0} \\

\hline

& OpenVLA~\shortcite{kim2024openvla}
& $\times$
& 0.0 & 0.0 & 20.0 & 0.0 & 20.0 & 0.0 & 0.0 & 0.0 & 0.0 & 0.0 & 4.0 \\
& CogAct~\shortcite{li2024cogact}
& $\times$
& 0.0 & 0.0 & 0.0 & 0.0 & 20.0 & 0.0 & 0.0 & 0.0 & 20.0 & 0.0 & 4.0 \\
& MoLeVLA~\shortcite{zhang2026mole}
& $\times$
& 0.0 & 20.0 & \textbf{60.0} & 0.0 & 40.0 & 0.0 & 0.0 & 0.0 & 0.0 & 0.0 & 12.0 \\
\rowcolor{gray!15}\cellcolor{white}
& OpenVLA~\shortcite{kim2024openvla}
& $\checkmark$
& 0.0 & 0.0 & 20.0 & 0.0 & 20.0 & 0.0 & 0.0 & 0.0 & 20.0 & \textbf{20.0} & 8.0 \\
\rowcolor{gray!15}\cellcolor{white}
& CogAct~\shortcite{li2024cogact}
& $\checkmark$
& 0.0 & 20.0 & 20.0 & 0.0 & 40.0 & 0.0 & 0.0 & 0.0 & 0.0 & \textbf{20.0} & 10.0 \\
\rowcolor{gray!15}\cellcolor{white}
& MoLeVLA~\shortcite{zhang2026mole}
& $\checkmark$
& 0.0 & 0.0 & 0.0 & 0.0 & 40.0 & 0.0 & 0.0 & 0.0 & 40.0 & \textbf{20.0} & 10.0 \\
\rowcolor{gray!15}
\multirow{-7}{*}{\cellcolor{white}\makecell{\textbf{Elevation} \\ \textbf{$+15$}}}
& \textbf{VM-VLA (Ours)}
& \textbf{$\checkmark$}
& \textbf{60.0} & \textbf{80.0} & \textbf{60.0} & \textbf{20.0} & \textbf{80.0} & \textbf{60.0} & \textbf{40.0} & \textbf{40.0} & \textbf{100.0} & \textbf{20.0} & \textbf{56.0} \\
\hline \hline

& OpenVLA~\shortcite{kim2024openvla}
& $\times$
& 3.3 & 16.7 & 40.0 & 10.0 & 30.0 & 0.0 & 10.0 & 0.0 & 13.3 & 6.7 & 13.0 \\
& CogAct~\shortcite{li2024cogact}
& $\times$
& 0.0 & 0.0 & 30.0 & 0.0 & 43.3 & 0.0 & 6.7 & 6.7 & 13.3 & 3.3 & 10.3 \\
& MoLeVLA~\shortcite{zhang2026mole}
& $\times$
& 3.3 & 26.7 & 40.0 & 6.7 & 36.7 & 0.0 & 0.0 & 3.3 & 0.0 & 0.0 & 11.7 \\
\rowcolor{gray!15}\cellcolor{white}
& OpenVLA~\shortcite{kim2024openvla}
& $\checkmark$
& 3.3 & 33.3 & 23.3 & 13.3 & 30.0 & 3.3 & 3.3 & 0.0 & 43.3 & \textbf{16.7} & 17.0 \\
\rowcolor{gray!15}\cellcolor{white}
& CogAct~\shortcite{li2024cogact}
& $\checkmark$
& 0.0 & 33.3 & 16.7 & 6.7 & 53.3 & 16.7 & 16.7 & 10.0 & 6.7 & 6.7 & 16.7 \\
\rowcolor{gray!15}\cellcolor{white}
& MoLeVLA~\shortcite{zhang2026mole}
& $\checkmark$
& 26.7 & 30.0 & 30.0 & 13.3 & 23.3 & 13.3 & 20.0 & 6.7 & 16.7 & 6.7 & 18.7 \\
\rowcolor{gray!15}
\multirow{-7}{*}{\cellcolor{white}\makecell{\textbf{Novel} \\ \textbf{Avg.}}}
& \textbf{VM-VLA (Ours)}
& \textbf{$\checkmark$}
& \textbf{36.7} & \textbf{73.3} & \textbf{63.3} & \textbf{26.7} & \textbf{70.0} & \textbf{43.3} & \textbf{33.3} & \textbf{16.7} & \textbf{50.0} & 13.3 & \textbf{42.7} \\
\bottomrule
\end{tabular}%
\caption{\textbf{Performance comparison with existing VLA models across ten RLBench tasks.}
``Train MV'' indicates whether multi-view data is used during training. We report task-wise success rates under each view setting. \rev{$^{*}$: rows taken from MoLe-VLA~\cite{zhang2026mole}, including the reported averages.}}
\label{tab:rlbench_result_detail}
\end{table*}

\begin{table*}[htbp]
\centering

\setlength{\tabcolsep}{4pt}
\resizebox{\textwidth}{!}{
\begin{tabular}{l|c|cc|c|ccc|c|ccc|c|ccc}
\toprule
\multirow{3}{*}{Method}
& \multirow{3}{*}{\thead{Train \\ MV}}
& \multirow{3}{*}{\textbf{Orig.}} 
& \multirow{3}{*}{\textbf{\thead{Novel\\Avg.}}}
& \multicolumn{4}{c|}{Move Tennis Ball}
& \multicolumn{4}{c|}{Push Cylinder}
& \multicolumn{4}{c}{Lift Cup} \\
\cmidrule{5-16}
&
&  
& 
& \multirow{2}{*}{Orig.} & \multicolumn{3}{c|}{Novel}
& \multirow{2}{*}{Orig.} & \multicolumn{3}{c|}{Novel}
& \multirow{2}{*}{Orig.} & \multicolumn{3}{c}{Novel} \\
\cmidrule{6-8}\cmidrule{10-12}\cmidrule{14-16}
&
&  & 
&  & View1 & View2 & View3
&  & View1 & View2 & View3
&  & View1 & View2 & View3 \\
\midrule

OpenVLA~\cite{kim2024openvla} 
& $\times$ & 66.7 & 0  
& 70.0 & 0.0 & 0.0 & 0.0
& 70.0 & 0.0 & 0.0 & 0.0
& 60.0 & 0.0 & 0.0 & 0.0 \\
${\pi_{0.5}}^\dagger$~\cite{intelligence2025pi05}
& $\times$ & 70.0 & 3.3 
& 70.0 & 0.0 & 0.0 & 0.0
& 80.0 & 10.0 & 0.0 & 10.0
& 60.0 & 10.0 & 0.0 & 0.0 \\

\midrule

\rowcolor{gray!15} OpenVLA~\cite{kim2024openvla}
& $\checkmark$
& \cellcolor{gray!12}60.0 & \cellcolor{gray!12}23.3
& 60.0 & 30.0 & 20.0 & 30.0
& 60.0 & 20.0 & 10.0 & 20.0
& 60.0 & 20.0 & 30.0 & 30.0 \\

\rowcolor{gray!15} ${\pi_{0.5}}^\dagger$~\cite{intelligence2025pi05}
& $\checkmark$
& \cellcolor{gray!12}70.0 & \cellcolor{gray!12}25.6
& 70.0 & 20.0 & 10.0 & 20.0
& 70.0 & 30.0 & 20.0 & 30.0
& 70.0 & 40.0 & 30.0 & 30.0 \\

\rowcolor{gray!15} \textbf{VM-VLA}
& \textbf{$\checkmark$}
& \textbf{86.7} & \textbf{77.8}
& \textbf{90.0} & \textbf{90.0} & \textbf{80.0} & \textbf{70.0}
& \textbf{90.0} & \textbf{80.0} & \textbf{70.0} & \textbf{90.0}
& \textbf{80.0} & \textbf{70.0} & \textbf{80.0} & \textbf{70.0} \\

\bottomrule
\end{tabular}
}
\caption{\textbf{Real-world evaluation.} ``Orig'' denotes the primary camera view used during data collection, and ``Novel Avg.'' denotes the average success rate across all novel test views. ``View1'' indicates a positive elevation shift, and ``View2/3'' indicate positive/negative azimuth shifts. All values are success rates (\%). $\dagger$ denotes models fine-tuned from a released \rev{multi-camera} configuration under our single-image protocol.}
\label{tab:sup_real_world}
\end{table*}

\subsection{Video Demo of Real-world Experiments}

We provide video demonstrations of our real-world experiments \rev{on the project page (\url{https://vmvla.github.io})}, covering three manipulation tasks. In these experiments, we compare our method with $\pi_{0.5}$~\cite{intelligence2025pi05} trained using randomly sampled multi-view images. For a fair comparison, both methods are trained on the same teleoperation data and evaluated under identical object placements and initial scene configurations.

The videos show that both methods perform well under the original camera viewpoint. However, under novel viewpoints, $\pi_{0.5}$ often fails to complete the tasks, whereas our method remains robust. This suggests that $\pi_{0.5}$ struggles to maintain spatial alignment when the input viewpoint changes, leading to degraded manipulation performance. In contrast, our method better preserves viewpoint-consistent spatial understanding and successfully executes the tasks across different camera poses.

We also include an additional extreme setting in which the camera used as the VLA input is manually held and moved during execution. This creates a challenging scenario where the viewpoint is unstable and continuously changing. Even under this dynamic-view condition, our method successfully completes the tasks, further demonstrating its robustness to viewpoint variation in real-world deployment.

\bigskip

\end{document}